\documentclass[11pt]{article}
\PassOptionsToPackage{table}{xcolor}
\ifdefined\pdfinfoomitdate\pdfinfoomitdate=1\fi
\ifdefined\pdftrailerid\pdftrailerid{}\fi
\ifdefined\pdfsuppressptexinfo\pdfsuppressptexinfo=15\fi
\ifdefined\pdfminorversion\pdfminorversion=7\relax\fi
\usepackage[preprint]{acl}
\usepackage{times,latexsym}
\usepackage[T1]{fontenc}
\usepackage[utf8]{inputenc}
\usepackage{microtype}
\usepackage{amsmath,amssymb,amsthm}
\usepackage{graphicx}
\usepackage{xurl}
\usepackage{booktabs,tabularx}
\usepackage{placeins}
\usepackage{xltabular}

\theoremstyle{plain}
\newtheorem{proposition}{Proposition}

\newcolumntype{L}[1]{>{\hsize=#1\hsize\raggedright\arraybackslash}X}
\newcolumntype{R}[1]{>{\hsize=#1\hsize\raggedleft\arraybackslash}X}
\newcolumntype{C}[1]{>{\hsize=#1\hsize\centering\arraybackslash}X}
\definecolor{everaHeading}{RGB}{29,68,109}
\definecolor{everaRule}{RGB}{88,112,135}
\definecolor{everaBand}{RGB}{233,242,250}
\definecolor{everaGainInk}{RGB}{24,111,111}
\definecolor{everaLossInk}{RGB}{152,69,38}
\newcommand{\everaGain}[1]{\textcolor{everaGainInk}{\footnotesize\,+#1}}
\newcommand{\everaLoss}[1]{\textcolor{everaLossInk}{\footnotesize\,$-$#1}}
\newcommand{\everaTie}{{\footnotesize\,0.00}}
\newcommand{\everaMissing}{\makebox[2.25em][c]{--}}
\newcommand{\gooddecrease}[1]{\textcolor{everaGainInk}{$-$#1}}
\newcommand{\gain}[1]{\textcolor{everaGainInk}{+#1}}
\newcommand{\loss}[1]{\textcolor{everaLossInk}{$-$#1}}

\hypersetup{
  pdftitle={EVERA: Data-Free Self-Evolution of Unified Multimodal Models through Verifiable Experience},
  pdfauthor={Junming Liu, Wentao Wang, Tianyi Tan, Binghang Lu, Yirong Chen, Changhong Mou, Ding Wang, Guang Lin}
}
\title{EVERA: Data-Free Self-Evolution of Unified\\
Multimodal Models through Verifiable Experience}
\author{%
  \textbf{Junming Liu}$^{1,*}$ \quad \textbf{Wentao Wang}$^{2,*}$ \quad \textbf{Tianyi Tan}$^{3}$ \quad \textbf{Binghang Lu}$^{4}$\\[2pt]
  \textbf{Yirong Chen}$^{5}$ \quad \textbf{Changhong Mou}$^{6}$ \quad \textbf{Ding Wang}$^{7}$ \quad \textbf{Guang Lin}$^{4,\dagger}$\\[5pt]
  {\normalfont\small $^{1}$\,University of Melbourne \qquad $^{2}$\,Peking University}\\
  {\normalfont\small $^{3}$\,Arizona State University \quad $^{4}$\,Purdue University \quad $^{5}$\,Stanford University}\\
  {\normalfont\small $^{6}$\,Utah State University \qquad $^{7}$\,City University of Hong Kong (Dongguan)}\\[3pt]
  {\normalfont\small $^{*}$Equal contribution \qquad $^{\dagger}$Corresponding author \enspace
    \href{mailto:guanglin@purdue.edu}{\texttt{guanglin@purdue.edu}}}%
}

\begin{document}
\maketitle

\begin{abstract}
Unified multimodal models can learn from tasks, images, and solutions they generate themselves. Many self-evolution methods select these examples using uncertainty or response agreement. A central question is whether training on the selected examples improves performance on independent problems. We introduce \textit{EVERA}, a data-free self-evolution framework driven by externally verified experience. Starting from a single frozen backbone, \textit{EVERA} coordinates four roles across three adapters -- a \textbf{Proposer}, a visual \textbf{Generator}, a generative \textbf{Solver}, and a JEV \textbf{Decision Solver} that ranks a finite set of candidate actions in a single forward pass. These roles are optimized \textbf{jointly} and \textbf{co-evolve} through external verification: the Proposer and Generator receive a reward that includes one-step reference risk reduction weighted by proposal novelty, the generative Solver learns from verified outcomes, and a validation gate checks each proposed joint update. After initial alignment, this process builds a self-improving multimodal curriculum from generated tasks and verified outcomes. Across three backbones, \textit{EVERA} improves multimodal reasoning, code generation, and GUI grounding. On MathVista-mini, LLaDA2.0-Uni gains 8.60 points over Base and leads the strongest matched baseline by 7.60 points. HumanEval gains reach 4.88 points, and GenEval scores rise on all three backbones.
\end{abstract}

\section{Introduction}
\label{sec:introduction}

Unified multimodal models can propose tasks, synthesize images, and generate solutions within a single architecture, offering a scalable path toward data-free self-evolution. In practice, however, self-generated tasks and images are often invalid, repetitive, or mismatched to the learner's abilities. Training on such unverified experience reinforces errors and amplifies distributional bias, making reliable feedback and curriculum construction central challenges for multimodal self-evolution.

\begin{figure}[!t]
    \centering
    \includegraphics[width=\columnwidth]{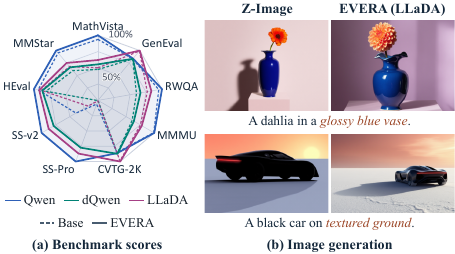}
    \caption{\textbf{EVERA across backbones.} (a) Scores relative to the best on each axis (Table~\ref{tab:evera_generation}). (b) Matched examples from Z-Image and evolved LLaDA2.0-Uni.}
    \label{fig:evera_intro}
\end{figure}

To reduce reliance on human-curated data, recent work has explored autonomous task generation and self-improvement. In language reasoning, STaR and SPIN iterate on model-generated rationales or responses~\citep{zelikman2022star,chen2024spin}, while Absolute Zero and R-Zero guide self-generated tasks via execution feedback, solver uncertainty, or majority voting~\citep{zhao2025absolutezero,huang2026rzero}. In multimodal settings, MM-Zero constructs program-rendered visual tasks, and Ask, Solve, Generate coordinates proposal, image synthesis, and solving through self-consistency~\citep{li2026mmzero,thawkar2026ask}. Yet these methods evaluate generated experiences with local heuristics such as executability, uncertainty, or response agreement, without testing during curriculum scoring whether training on them improves performance on independent tasks. These multimodal methods optimize visual synthesis for input rendering or local self-consistency. We use learning progress on an independent reference distribution to guide visual synthesis.

In this paper, we introduce \textit{EVERA}, a data-free self-evolution framework driven by externally verified experience. Four roles \textbf{co-evolve} on a frozen backbone. The \textbf{Proposer} $P$ and generative \textbf{Solver} $S$ share a language adapter. The visual \textbf{Generator} $G$ and JEV \textbf{Decision Solver} $J$ each have a separate adapter. As detailed in Section~\ref{sec:method}, each round begins with $P$ proposing tasks and $G$ synthesizing visual representations when needed, while external verifiers evaluate candidate and solver outcomes independently. Rather than scoring batches with static heuristics, \textit{EVERA} takes a temporary adaptation step on $J$ and rewards $P$ and $G$ for diverse batches that reduce error on independent reference tasks. Meanwhile, $S$ learns from verified solution rewards, policy gradients update the generation roles, and meta-gradients update $J$ through the temporary step.

We evaluate \textit{EVERA} on autoregressive Qwen3.5-9B, discrete-diffusion dQwen3.5-9B, and early-fusion LLaDA2.0-Uni. Figure~\ref{fig:evera_intro}(a) compares each backbone before and after self-evolution. All three improve on mathematical reasoning, code generation, GUI grounding, and real-world visual QA. Figure~\ref{fig:evera_intro}(b) pairs images from Z-Image and evolved LLaDA2.0-Uni under the same prompts to illustrate how each model renders color and surface texture. The acquired capabilities also transfer to decision tasks held out from the self-evolution curriculum, including DecisionBench and BLINK. Our main contributions are as follows.

\begin{itemize}
    \item \textbf{Unified self-evolution.} EVERA couples task proposal, native image synthesis, generative solving, and JEV decision-making across three adapters on a frozen multimodal backbone, supervised solely by independently verified environment outcomes.
    \item \textbf{Progress-driven curriculum.} We train task and image generation directly from post-step reference error reduction and feature diversity, supported by a sufficient condition for positive teaching gain and proofs of gradient correctness.
    \item \textbf{Gains across architectures.} On LLaDA2.0-Uni, \textit{EVERA} leads the matched baselines across the benchmarks in Table~\ref{tab:curriculum_controls}. Gains in multimodal reasoning, coding, and GUI grounding extend across all three architectures.
\end{itemize}

\section{Related Work}
\label{sec:related_work}

\subsection{Self-Evolution with Verifiable Feedback}

A major direction in recent research is autonomous self-evolution, which aims to improve models through their own generated tasks and interactions without human labels. Early approaches refine reasoning using self-generated rationales or adversarial self-play against demonstrations~\citep{zelikman2022star,chen2024spin}. More recent frameworks co-evolve task generation and solving using execution feedback, solver uncertainty, or majority-vote supervision~\citep{zhao2025absolutezero,huang2026rzero}, and extend this loop to multimodal tasks via program rendering or self-consistency rewards~\citep{li2026mmzero,thawkar2026ask}. These methods use proxies such as executability or agreement to score generated tasks. \textit{EVERA} distinguishes itself by evaluating generated curricula through actual risk reduction on an independent reference set after a trial update, while grounding all supervision in externally verified outcomes.

\subsection{Unified Multimodal Architectures}

Unified multimodal models have emerged as a versatile paradigm for handling visual understanding and image generation within a single architecture. Representative designs explore early fusion over interleaved text and image tokens~\citep{team2024chameleon}, hybrid autoregressive text modeling with discrete image diffusion~\citep{xie2025showo}, and decoupled visual encoding with autoregressive--flow generation~\citep{wu2025janus,ma2025janusflow}. More recent systems scale unified modeling through token-based autoregression, large-scale multimodal pretraining, and discrete diffusion~\citep{wang2024emu3,deng2025bagel,inclusionai2026lladauni}. While prior work primarily leverages these architectures for standard multimodal training and inference, \textit{EVERA} builds on this shared backbone to coordinate four co-evolving roles across three adapters, optimizing generated images directly for their downstream learning utility.

\subsection{Adaptive Curricula and Learning to Teach}

Curriculum learning improves optimization by adapting the sequence and distribution of training examples~\citep{bengio2009curriculum}. Automated curriculum methods select tasks based on learning progress, minimax regret, or estimated learning potential~\citep{graves2017curriculum,portelas2020alpgmm,dennis2020paired,jiang2021plr}, while open-ended self-play frameworks co-evolve agents alongside generated environments~\citep{sukhbaatar2018asymmetric,wang2019poet}. Related bilevel and meta-learning approaches differentiate through inner optimization steps to optimize loss functions, example weights, pseudo-labels, or synthetic training data~\citep{wu2018teaching,ren2018reweight,pham2021metapseudolabels,finn2017maml,franceschi2018bilevel,wang2018dataset}. Unlike static offline curricula or single-modality reweighting, \textit{EVERA} brings bilevel teaching signals into an online multimodal loop, combining one-step reference-risk reduction with batch diversity to jointly update task generation, visual synthesis, and decision solving.

\begin{figure*}[t]
    \centering
    \includegraphics[width=\textwidth]{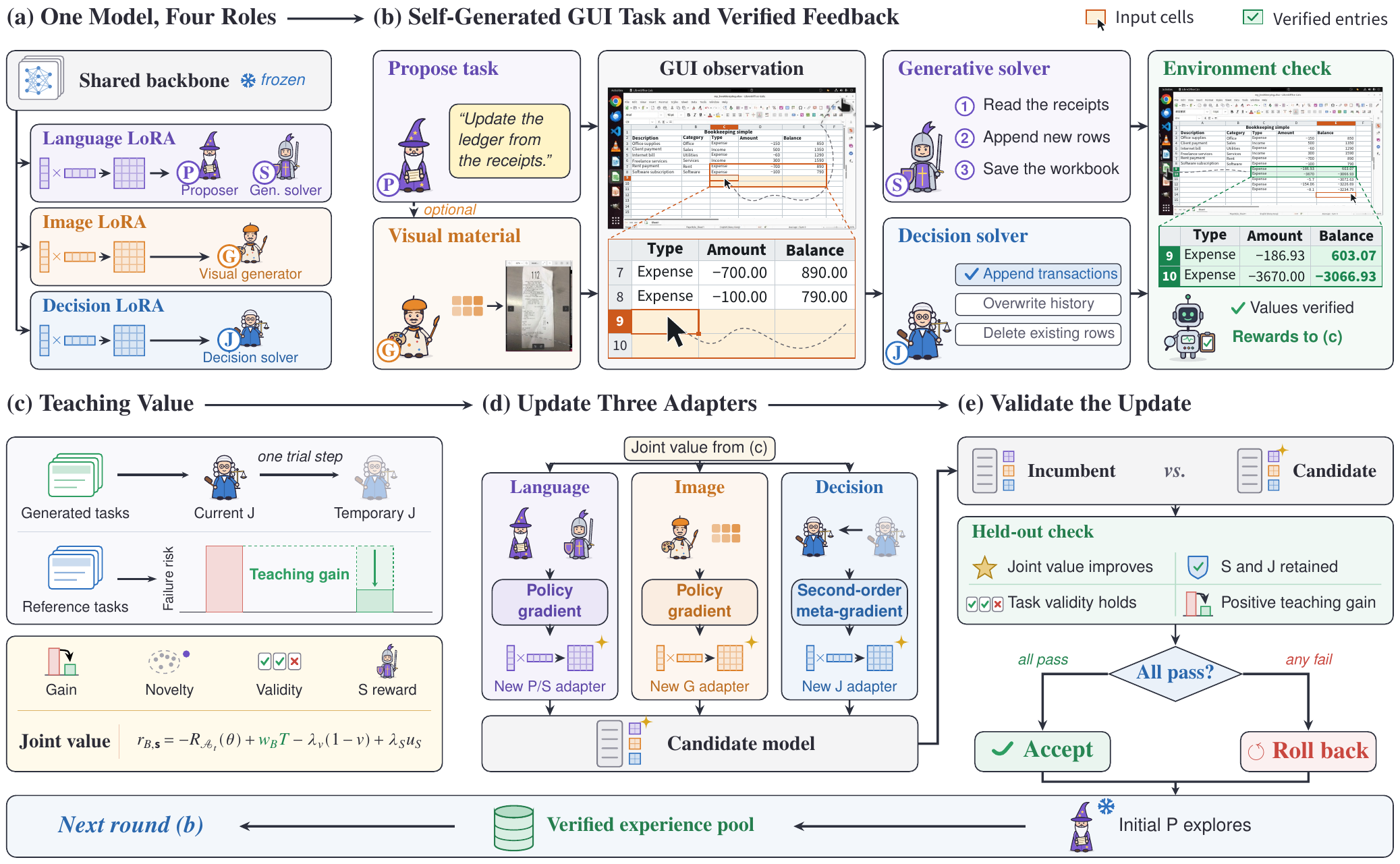}
    \caption{\textbf{One EVERA round.}
    \textbf{a} Four roles share a frozen backbone and three adapters.
    \textbf{b} In an illustrative receipt-to-ledger task, $S$ updates the ledger and $J$ selects a ledger action. The environment checks the entries.
    \textbf{c} A trial step measures teaching gain for the curriculum reward in Eq.~\eqref{eq:curriculum_reward}.
    \textbf{d} Policy gradients update $P/S$ and $G$, while a second-order meta-gradient updates $J$.
    \textbf{e} The gate accepts or rolls back the joint update.}
    \label{fig:evera_overview}
\end{figure*}

\section{Method}
\label{sec:method}

\subsection{Overview and Architecture}
\label{sec:model}

We propose \textit{EVERA}, a data-free self-evolution framework built around four roles on a frozen unified multimodal backbone: a \textbf{Proposer} $P$, a visual \textbf{Generator} $G$, a generative \textbf{Solver} $S$, and a JEV \textbf{Decision Solver} $J$. As illustrated in Figure~\ref{fig:evera_overview}, \textit{EVERA} operates in an iterative closed loop where $P$ proposes tasks, $G$ synthesizes visual inputs when required, and external environments independently verify outputs from both $S$ and $J$. Rather than relying on heuristic proxies, Section~\ref{sec:objective} evaluates each generated batch by how much a one-step trial update on $J$ reduces error on an independent reference set, weighted by feature diversity. Section~\ref{sec:optimization} then updates $P$, $G$, and $S$ via policy gradients and $J$ via exact second-order meta-gradients. Finally, Section~\ref{sec:validation} validates candidate updates on held-out checks, rolling back failures and expanding the verified task archive for the next round.

\paragraph{Architecture and Verification.}
Across all four roles, the pretrained multimodal backbone, visual encoder, pixel decoder, and JEV readout head remain frozen~\citep{inclusionai2026lladauni}, restricting adaptation to three low-rank adapters~\citep{hu2022lora}: a language adapter $\psi_P$ shared by $P$ and $S$, a visual adapter $\psi_G$ for $G$ tailored to the backbone's visual interface, and a decision adapter $\theta$ for $J$. In each episode, $P$ creates a task prompt and candidate actions. Only tasks requesting images activate $G$, which samples discrete image codes or continuous conditioning vectors that the frozen pixel decoder renders into an image for the observation $o$. Given $o$, $J$ scores a finite candidate set $\mathcal{C}(o)$ via a softmax policy $\pi^J_\theta$, while $S$ independently generates a full solution such as text, code, or an action trajectory. External environments verify all candidate actions and solutions from $S$ against execution outcomes or interface states, returning rewards $r_E \in [0,1]$. At round $t$, a batch $B$ of $m$ proposals is filtered to a valid subset $B_{\mathrm{valid}}$ in which each retained proposal has candidates with at least two distinct reward values. The reference distribution $\mathcal A_t$ stays fixed within each round and starts with independently verified base-model proposals.

\subsection{Curriculum Objective}
\label{sec:objective}

The core of \textit{EVERA} is a curriculum reward that evaluates each generated batch by its realized learning progress on $J$, representation novelty, proposal validity, and solving utility on $S$ (Figures~\ref{fig:evera_task_examples} and~\ref{fig:evera_sql_revision}).

\paragraph{Teaching Gain via Inner Update.}
We quantify the teaching value of a batch $B$ by measuring how a temporary update on $J$ changes its expected failure risk over the reference distribution $\mathcal{A}_t$:
\begin{equation}
    R_{\mathcal{A}}(\theta)
    =
    \mathbb{E}_{o\sim\mathcal{A}}
    \!\left[
        1-
        \sum_{a\in\mathcal{C}(o)}
        \pi^J_{\theta}(a\mid o)\,r_E(o,a)
    \right].
    \label{eq:reference_risk}
\end{equation}
Summing over finite candidates eliminates candidate-action sampling variance for a given task and enables second-order differentiation through the inner step. To measure what $J$ learns from $B$, we compute an inner loss over valid proposals $i \in B_{\mathrm{valid}}$ with observations $o^{(i)}$ that increases the probability of the highest-reward candidates, as defined in Appendix~\ref{app:role_interfaces}.
\begin{equation}
    \ell_B(\theta)
    =
    \frac{1}{m}
    \sum_{i\in B_{\mathrm{valid}}}
    \ell_{\mathrm{set}}(J_{\theta},o^{(i)}).
    \label{eq:inner_loss}
\end{equation}
Dividing by $m$ scales down the trial step when valid proposals are scarce, complementing the explicit validity penalty in Eq.~\eqref{eq:curriculum_reward}. We then take one functional SGD step with inner learning rate $\alpha$,
\begin{equation}
    \theta^{+}
    =
    \theta-\alpha\nabla_{\theta}\ell_B(\theta),
    \label{eq:inner_update}
\end{equation}
and measure the realized teaching gain as the resulting reduction in reference risk:
\begin{equation}
    T(B,\theta)
    =
    R_{\mathcal{A}_t}(\theta)
    -
    R_{\mathcal{A}_t}(\theta^{+}).
    \label{eq:teaching_gain}
\end{equation}
Positive $T$ indicates lower reference risk. To maintain broad coverage in $\mathcal A_t$, the frozen initial proposer expands the archive while $\zeta=0.25$ preserves an initial-task component (Eq.~\eqref{eq:reference_mixture}). Proposition~\ref{prop:positive_teaching} and Appendix~\ref{app:proof_teaching} give a sufficient condition for a positive update.

\paragraph{Novelty Weighting.}
To discourage repetitive curricula, we extract normalized proposal features from the frozen backbone. Let $\mathbf{K}_t$ be the $\kappa$-regularized second-moment matrix of past verified features with $\kappa>0$, and let $\mathbf{M}_B$ be the feature outer-product sum over valid proposals in $B$, as defined in Appendix~\ref{app:memory_details}. We measure marginal coverage via the normalized log-determinant gain:
\begin{equation}
    \nu_t(B)
    =
    \frac{
        \log\det(\mathbf{K}_t\!+\!\mathbf{M}_B)
        -
        \log\det\mathbf{K}_t
    }{
        m\log(1+1/\kappa)
    },
    \label{eq:historical_novelty}
\end{equation}
which measures new feature coverage while discounting redundancy within $B$. We set the teaching weight to $w_B=\beta(1+\eta\nu_t(B))\in(0,1]$ under the conditions in Proposition~\ref{prop:novelty_bound}.

\begin{table*}[t]
    \centering
    \small
    \setlength{\tabcolsep}{3.25pt}
    \begin{tabularx}{\textwidth}{@{} >{\raggedright\arraybackslash}X r *{9}{r} @{}}
        \arrayrulecolor{everaRule}\toprule
        & & \multicolumn{3}{c}{\textbf{\color{everaHeading}Qwen3.5-9B}} & \multicolumn{3}{c}{\textbf{\color{everaHeading}dQwen3.5-9B}} & \multicolumn{3}{c}{\textbf{\color{everaHeading}LLaDA2.0-Uni}} \\
        \cmidrule(lr){3-5}\cmidrule(lr){6-8}\cmidrule(lr){9-11}
        \textbf{\color{everaHeading}Benchmark} & \textcolor{everaHeading}{$N$} & \textbf{\color{everaHeading}Base} & \textbf{\color{everaHeading}EVERA} & \textcolor{everaHeading}{$\Delta$} & \textbf{\color{everaHeading}Base} & \textbf{\color{everaHeading}EVERA} & \textcolor{everaHeading}{$\Delta$} & \textbf{\color{everaHeading}Base} & \textbf{\color{everaHeading}EVERA} & \textcolor{everaHeading}{$\Delta$} \\
        \midrule
        \rowcolor{everaBand}[0pt][0pt]\multicolumn{11}{@{}l@{}}{\textbf{\color{everaHeading}Text and code generation}} \\
        GSM8K & 1,319 & 88.32 & \textbf{90.52} & \gain{2.20} & 78.01 & \textbf{80.59} & \gain{2.58} & 77.86 & \textbf{80.59} & \gain{2.73} \\
        MATH-500 & 500 & 78.40 & \textbf{80.80} & \gain{2.40} & 47.60 & \textbf{51.00} & \gain{3.40} & 52.40 & \textbf{55.60} & \gain{3.20} \\
        HumanEval & 164 & 69.51 & \textbf{74.39} & \gain{4.88} & 60.37 & \textbf{64.63} & \gain{4.27} & 65.85 & \textbf{68.29} & \gain{2.44} \\
        HumanEval+ & 164 & 62.80 & \textbf{67.07} & \gain{4.27} & 55.49 & \textbf{58.54} & \gain{3.05} & 61.59 & \textbf{63.41} & \gain{1.83} \\
        MBPP & 500 & 62.80 & \textbf{66.00} & \gain{3.20} & 53.60 & \textbf{57.00} & \gain{3.40} & 49.20 & \textbf{52.60} & \gain{3.40} \\
        MBPP+ & 378 & 64.02 & \textbf{66.14} & \gain{2.12} & 49.47 & \textbf{52.12} & \gain{2.65} & 62.70 & \textbf{64.55} & \gain{1.85} \\
        MMLU (gen.) & 14,042 & 75.84 & \textbf{76.11} & \gain{0.27} & \textbf{73.10} & 72.81 & \loss{0.29} & 57.40 & \textbf{58.34} & \gain{0.94} \\
        \addlinespace[2pt]
        \rowcolor{everaBand}[0pt][0pt]\multicolumn{11}{@{}l@{}}{\textbf{\color{everaHeading}Vision-language QA}} \\
        MMStar & 1,500 & 61.07 & \textbf{64.07} & \gain{3.00} & 38.33 & \textbf{42.53} & \gain{4.20} & 43.53 & \textbf{48.13} & \gain{4.60} \\
        MMMU-val & 900 & 55.56 & \textbf{56.11} & \gain{0.56} & 34.11 & \textbf{35.78} & \gain{1.67} & 42.33 & \textbf{43.67} & \gain{1.33} \\
        MathVista-mini & 1,000 & 66.70 & \textbf{71.20} & \gain{4.50} & 33.80 & \textbf{39.50} & \gain{5.70} & 35.60 & \textbf{44.20} & \gain{8.60} \\
        RealWorldQA & 765 & 73.07 & \textbf{76.99} & \gain{3.92} & 46.27 & \textbf{51.11} & \gain{4.84} & 59.22 & \textbf{64.18} & \gain{4.97} \\
        \addlinespace[2pt]
        \rowcolor{everaBand}[0pt][0pt]\multicolumn{11}{@{}l@{}}{\textbf{\color{everaHeading}Image generation}} \\
        GenEval & 553 & 72.36 & \textbf{72.92} & \gain{0.56} & 72.24 & \textbf{72.52} & \gain{0.28} & 86.20 & \textbf{86.92} & \gain{0.72} \\
        DPG-Bench & 1,065 & \textbf{83.86} & 83.72 & \loss{0.14} & 86.41 & \textbf{86.56} & \gain{0.15} & 86.94 & \textbf{87.18} & \gain{0.24} \\
        OneIG-EN & 1,120 & 39.40 & \textbf{39.85} & \gain{0.45} & \textbf{38.80} & 38.62 & \loss{0.18} & 49.60 & \textbf{49.82} & \gain{0.22} \\
        UniGenBench-EN & 600 & 73.04 & \textbf{73.58} & \gain{0.54} & 70.78 & \textbf{71.05} & \gain{0.27} & 78.40 & \textbf{78.95} & \gain{0.55} \\
        CVTG-2K & 2,000 & 63.95 & \textbf{64.76} & \gain{0.81} & 65.06 & \textbf{65.52} & \gain{0.46} & 74.20 & \textbf{74.98} & \gain{0.78} \\
        WISE & 1,000 & \textbf{41.30} & 41.10 & \loss{0.20} & 46.60 & \textbf{46.70} & \gain{0.10} & \textbf{66.50} & 66.30 & \loss{0.20} \\
        \addlinespace[2pt]
        \rowcolor{everaBand}[0pt][0pt]\multicolumn{11}{@{}l@{}}{\textbf{\color{everaHeading}GUI grounding}} \\
        ScreenSpot-v2 JEV & 1,272 & 22.80 & \textbf{58.41} & \gain{35.61} & 0.31 & \textbf{45.91} & \gain{45.60} & 10.22 & \textbf{51.10} & \gain{40.88} \\
        ScreenSpot-v2 LM & 1,272 & 82.23 & \textbf{89.70} & \gain{7.47} & 49.69 & \textbf{72.17} & \gain{22.48} & 2.59 & \textbf{63.60} & \gain{61.01} \\
        ScreenSpot-Pro JEV & 1,581 & 1.64 & \textbf{26.88} & \gain{25.24} & 0.00 & \textbf{20.81} & \gain{20.81} & 0.19 & \textbf{23.40} & \gain{23.21} \\
        ScreenSpot-Pro LM & 1,581 & 35.10 & \textbf{45.22} & \gain{10.12} & 7.84 & \textbf{24.29} & \gain{16.45} & 0.19 & \textbf{25.05} & \gain{24.86} \\
        \bottomrule
    \end{tabularx}
\caption{\textbf{Paired results across backbones.}
Base and \textit{EVERA} share identical evaluation protocols and sampling budgets across all tasks.
$N$ counts evaluation items or prompts.
ScreenSpot JEV predicts six digits in one forward pass, three per axis (Appendix~\ref{app:evaluation_units}).
$\Delta$ denotes the score change from Base before rounding.
Bold marks the better score in each pair.}
\label{tab:evera_generation}
\end{table*}

\paragraph{Composite Curriculum Reward.}
Let $v(B)=|B_{\mathrm{valid}}|/m$ denote the proposal validity rate, and let $u_S(B,\mathbf{s}) = \frac{1}{m}\sum_{i\in B_{\mathrm{valid}}} r_E(o^{(i)},s^{(i)})$ denote the mean verified solver reward per proposal (with zero contribution from invalid proposals). We combine current reference risk, novelty-weighted teaching gain, validity, and solving utility into a single scalar reward:
\begin{equation}
\begin{aligned}
    r_{B,\mathbf{s}}
    ={}&-R_{\mathcal{A}_t}(\theta)+w_BT(B,\theta)\\
    &-\lambda_v\bigl(1-v(B)\bigr)
    +\lambda_S u_S(B,\mathbf{s}),
\end{aligned}
\label{eq:curriculum_reward}
\end{equation}
with weights $\lambda_v\geq0$ and $\lambda_S>0$. Maximizing the expected reward defines our joint objective:
\begin{equation}
    \Phi(\psi_P,\psi_G,\theta)
    =
    \mathbb{E}_{B,\mathbf{s}}
    \left[r_{B,\mathbf{s}}\right].
    \label{eq:common_objective}
\end{equation}

\begin{table*}[t]
    \centering
    \small
    \renewcommand{\arraystretch}{1}
    \setlength{\tabcolsep}{8.2pt}
    \begin{tabularx}{\textwidth}{>{\raggedright\arraybackslash}X *{6}{r}}
        \arrayrulecolor{everaRule}\toprule
        \textbf{\color{everaHeading}Method} & \textbf{\color{everaHeading}GSM8K} & \textbf{\color{everaHeading}MATH-500} & \textbf{\color{everaHeading}MathVista-mini} & \textbf{\color{everaHeading}GenEval} & \textbf{\color{everaHeading}SS-v2} & \textbf{\color{everaHeading}SS-Pro} \\
        \midrule
        LLaDA2.0-Uni Base & 77.86 & 52.40 & 35.60 & 86.20 & 10.22 & 0.19 \\
        \midrule
        R-Zero & 77.33 & 52.40 & 35.40 & 85.35 & 27.36 & 7.21 \\
        Ask, Solve, Generate & 77.56 & 52.80 & 35.70 & 86.64 & 34.83 & 11.83 \\
        J-Zero & 77.71 & 53.00 & 35.30 & 85.62 & 30.19 & 9.42 \\
        Absolute Zero & 76.95 & 54.00 & 36.50 & 84.95 & 28.62 & 8.16 \\
        MM-Zero & 77.41 & 53.20 & 36.60 & 86.41 & 36.40 & 13.09 \\
        Tool-R0 & 77.63 & 53.00 & 36.00 & 85.78 & 38.76 & 14.80 \\
        \midrule
        \rowcolor{everaBand}\textbf{\color{everaHeading}EVERA} & \textbf{80.59} & \textbf{55.60} & \textbf{44.20} & \textbf{86.92} & \textbf{51.10} & \textbf{23.40} \\
        \bottomrule
    \end{tabularx}
    \caption{\textbf{Self-evolution baselines on LLaDA2.0-Uni.} All methods share the same initialization and verifier and are evaluated after 128 parameter updates. SS-v2 and SS-Pro use six-digit JEV coordinate scoring on ScreenSpot-v2 and ScreenSpot-Pro. Bold marks the best score in each column.}
    \label{tab:curriculum_controls}
\end{table*}

\subsection{Joint Optimization}
\label{sec:optimization}

All three adapter groups are updated concurrently from the same incumbent snapshot. We train $P$, $S$, and $G$ via score-function policy gradients~\citep{williams1992reinforce}. Under stochastic sampling, both visual interfaces use the same gradient form, with log probabilities for discrete draws and log densities for continuous draws. Specifically, the shared language adapter $\psi_P$ receives the full curriculum reward in Eq.~\eqref{eq:curriculum_reward} for task proposals and task-level verified rewards for solutions from $S$, while the visual adapter $\psi_G$ is updated with the full curriculum reward on batches containing generated visual inputs.

For the decision adapter $\theta$, differentiating the joint objective $\Phi$ in Eq.~\eqref{eq:common_objective} through the inner update in Eq.~\eqref{eq:inner_update} yields an exact second-order meta-gradient. Write $H_B=\nabla_\theta^2\ell_B(\theta)$ and \mbox{$g_t(x)=\nabla_xR_{\mathcal A_t}(x)$}.
\begin{equation}
    \begin{aligned}
    \nabla_\theta\Phi = -\mathbb E_B\bigl[
       &(1-w_B)g_t(\theta)\\
       &+w_B(\mathbf I-\alpha H_B)^\top g_t(\theta^+)
    \bigr],
    \end{aligned}
    \label{eq:meta_gradient}
\end{equation}
where $\mathbf{I}$ is the identity matrix and the Hessian-vector product is computed via automatic differentiation~\citep{maclaurin2015hypergradient,franceschi2018bilevel,pearlmutter1994hessian}. In Eq.~\eqref{eq:meta_gradient}, $-\nabla_\theta\Phi$ averages convex combinations of the direct reference gradient $g_t(\theta)$ and the lookahead gradient $(\mathbf I-\alpha H_B)^\top g_t(\theta^+)$. Higher novelty shifts weight toward lookahead when $\eta>0$. Applying outer learning rates to the policy gradients and meta-gradient forms the candidate adapters $\psi_P'$, $\psi_G'$, and $\theta'$. Appendix~\ref{app:gradient_details} gives the complete gradient expressions and sampling replay rules.

\begin{table*}[t]
    \centering
    \small
    \renewcommand{\arraystretch}{1}
    \setlength{\tabcolsep}{6.85pt}
    \begin{tabularx}{\textwidth}{@{} >{\raggedright\arraybackslash}X *{6}{r} @{}}
        \arrayrulecolor{everaRule}\toprule
        \textbf{\color{everaHeading}Benchmark} & \textbf{\color{everaHeading}Base} & \textbf{\color{everaHeading}Frozen $P/G$} & \textbf{\color{everaHeading}GPS} & \textbf{\color{everaHeading}PA-GRPO} & \textbf{\color{everaHeading}EVERA} & \textcolor{everaHeading}{$\Delta$} \\
        \midrule
        \rowcolor{everaBand}[0pt][0pt]\multicolumn{7}{@{}l@{}}{\textbf{\color{everaHeading}Public text JEV}} \\
        AfriXNLI & 57.97 & 58.03 & 59.69 & 57.76 & \textbf{60.84} & \gain{2.87} \\
        ANLI & 69.06 & 69.11 & 69.63 & 69.19 & \textbf{72.41} & \gain{3.34} \\
        MMLU & 77.55 & 77.57 & 77.75 & 77.71 & \textbf{78.91} & \gain{1.36} \\
        \addlinespace[2pt]
        \rowcolor{everaBand}[0pt][0pt]\multicolumn{7}{@{}l@{}}{\textbf{\color{everaHeading}Visual reasoning and decision benchmarks}} \\
        BLINK -- macro accuracy & 67.94 & 67.89 & 67.68 & 67.90 & \textbf{71.23} & \gain{3.29} \\
        Hallusion & 75.71 & 75.66 & 75.71 & 75.60 & \textbf{78.65} & \gain{2.94} \\
        RealWorldQA & 75.63 & 75.63 & 75.97 & 76.40 & \textbf{79.19} & \gain{3.55} \\
        \addlinespace[2pt]
        \rowcolor{everaBand}[0pt][0pt]\multicolumn{7}{@{}l@{}}{\textbf{\color{everaHeading}DecisionBench and JevBench-Open}} \\
        Hard -- No-UL & 61.72 & 61.72 & 61.72 & 61.33 & \textbf{65.63} & \gain{3.91} \\
        Hard -- Choice & 46.58 & 46.58 & \textbf{50.68} & 50.00 & \textbf{50.68} & \gain{4.11} \\
        Hard -- Score Spearman $\rho$ & 36.83 & 36.47 & 36.65 & 35.61 & \textbf{39.42} & \gain{2.59} \\
        Hard -- Score MAE $\downarrow$ & 0.6238 & 0.6233 & 0.6235 & 0.6388 & \textbf{0.5812} & \gooddecrease{0.0426} \\
        Medium -- No-UL & 79.69 & 79.69 & 79.69 & 78.91 & \textbf{82.81} & \gain{3.13} \\
        Medium -- Choice & 78.08 & 78.08 & \textbf{80.82} & 78.08 & 79.45 & \gain{1.37} \\
        Medium -- Score Spearman $\rho$ & 83.88 & 83.76 & 83.88 & 84.19 & \textbf{84.95} & \gain{1.07} \\
        Medium -- Score MAE $\downarrow$ & 0.3961 & 0.3961 & 0.3956 & 0.3901 & \textbf{0.3784} & \gooddecrease{0.0177} \\
        JevBench-Open -- agreement & 79.65 & 79.65 & 79.65 & 79.65 & \textbf{82.68} & \gain{3.03} \\
        \addlinespace[2pt]
        \rowcolor{everaBand}[0pt][0pt]\multicolumn{7}{@{}l@{}}{\textbf{\color{everaHeading}Macro averages}} \\
        Text accuracy (24 tasks) & 77.64 & 77.62 & 77.55 & 77.72 & \textbf{78.79} & \gain{1.15} \\
        Visual accuracy (7 tasks) & 80.35 & 80.34 & 80.34 & 80.52 & \textbf{82.19} & \gain{1.84} \\
        Reference agreement (18 sources) & 77.97 & 77.93 & 77.81 & 77.92 & \textbf{79.31} & \gain{1.34} \\
        \bottomrule
    \end{tabularx}
    \caption{\textbf{Transfer to held-out decision tasks on Qwen3.5-9B.} With $P/G$ frozen, very few $J$-only updates passed the gate. PA-GRPO scores are averaged over two seeds. Bold marks the best score in each row. $\Delta$ gives the change from Base. Scores use a 0--100 scale except MAE, where lower is better. Appendix~\ref{app:evera_jev} reports per-task results and coverage for Base, Frozen $P/G$, and EVERA.}
    \label{tab:evera_jev_main}
\end{table*}

\begin{table*}[t]
    \centering
    \small
    \renewcommand{\arraystretch}{1}
    \setlength{\tabcolsep}{8.15pt}
    \begin{tabularx}{\textwidth}{>{\raggedright\arraybackslash}X *{8}{r}}
        \arrayrulecolor{everaRule}\toprule
        \textbf{\color{everaHeading}Method} & \textbf{\color{everaHeading}SS-v2} & \textbf{\color{everaHeading}SS-Pro} & \textbf{\color{everaHeading}VQA} & \textbf{\color{everaHeading}Text} & \textbf{\color{everaHeading}$\mathcal A_0$ risk}\,$\downarrow$ & \textbf{\color{everaHeading}Valid} & \textbf{\color{everaHeading}Mech.} & \textbf{\color{everaHeading}Cost} \\
        \midrule
        \rowcolor{everaBand}\textbf{\color{everaHeading}EVERA} & \textbf{51.10} & \textbf{23.40} & \textbf{82.11} & \textbf{79.62} & \textbf{12.74} & \textbf{38.52} & \textbf{9} & 1.000 \\
        \midrule
        Ordinary $J$ update & 47.48 & 18.98 & 75.24 & 77.03 & 18.02 & 29.34 & 6 & 0.859 \\
        Without historical novelty & 48.66 & 20.49 & 77.14 & 77.91 & 15.63 & 33.18 & 7 & 0.927 \\
        Frozen proposer $P$ & 49.45 & 21.06 & 77.93 & 78.43 & 14.41 & 34.89 & 8 & 0.969 \\
        Frozen generator $G$ & 48.98 & 20.18 & 76.68 & 78.89 & 14.87 & 35.71 & 7 & 0.953 \\
        First-order meta-gradient & 50.55 & 22.83 & 81.64 & 79.37 & 13.28 & 37.79 & \textbf{9} & 0.912 \\
        \bottomrule
    \end{tabularx}
    \caption{\textbf{Component ablations on LLaDA2.0-Uni.} SS-v2 and SS-Pro use six-digit JEV scoring. VQA and Text average JEV accuracy over 7 visual and 24 text benchmarks. $\mathcal A_0$ risk is the initial-reference failure rate. Valid measures proposal validity. Mech.\ counts distinct verification rules among valid proposals in accepted rounds. Cost is runtime relative to EVERA. Bold marks the best performance per metric.}
    \label{tab:evera_ablation}

    \par\bigskip
    \begin{minipage}{\linewidth}
        \centering
        \includegraphics[width=\linewidth]{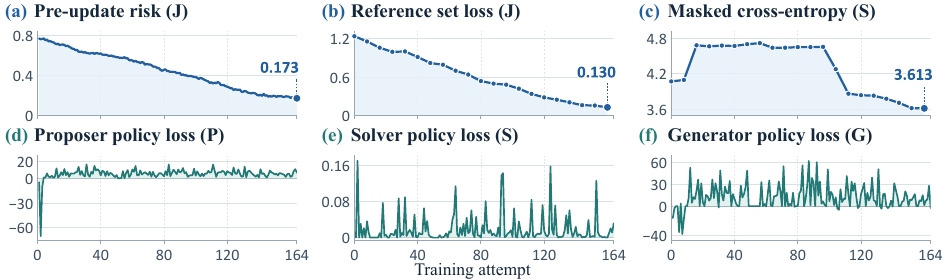}
        \captionsetup{hypcap=false}
        \captionof{figure}{\textbf{Training dynamics on LLaDA2.0-Uni.}
        \textbf{(a)} Pre-update risk (Eq.~\eqref{eq:reference_risk}) uses rotating tasks and shuffled candidates.
        \textbf{(b--c)} Every eight attempts (0--160), we measure set loss (Eq.~\eqref{eq:best_candidate_set_loss}) and token cross-entropy with all answer tokens masked on a fixed task set.
        \textbf{(d--f)} Policy losses for $P$, $S$, and $G$ across all 164 attempts.}
        \label{fig:uni_training_losses}
    \end{minipage}
\end{table*}

\subsection{Validation and Evolution}
\label{sec:validation}

The gate compares frozen candidate adapters $(\psi_P',\psi_G',\theta')$ against the incumbent $(\psi_P,\psi_G,\theta)$ on fresh batches with the same verifier and reference set. Acceptance requires objective improvement, validity, positive teaching gain, and retention for both solvers. Let $\psi_{\mathrm{init}}$ and $\theta_{\mathrm{init}}$ denote the initial language and decision adapters. Let $\Delta r$ denote candidate minus incumbent reward and $\Delta R_0^S=R^S_{\mathcal A_0}(\psi_P')-R^S_{\mathcal A_0}(\psi_{\mathrm{init}})$ the change in expected solver risk. We require
\begin{equation}
\begin{aligned}
    \operatorname{LCB}\bigl(\mathbb{E}[\Delta r]\bigr)
    &>\epsilon_{\mathrm{obj}},\\
    \operatorname{LCB}\bigl(\mathbb{E}[v(B')]\bigr)
    &\geq v_{\min},\\
    \operatorname{LCB}\bigl(\mathbb{E}[T(B',\theta')]\bigr)
    &>0,
\end{aligned}
\label{eq:acceptance_conditions}
\end{equation}
alongside initial-capability retention
\begin{equation}
\begin{aligned}
    R_{\mathcal{A}_0}(\theta')
    &\leq R_{\mathcal{A}_0}(\theta_{\mathrm{init}})
    +\epsilon_{\mathrm{ret}},\\
    \operatorname{UCB}(\Delta R_0^S)
    &\leq\epsilon_{\mathrm{ret}}^{S},
\end{aligned}
\label{eq:retention_condition}
\end{equation}
with margins $\epsilon_{\mathrm{obj}}>0$, $v_{\min}$, $\epsilon_{\mathrm{ret}}$, and $\epsilon_{\mathrm{ret}}^S$.

We evaluate $J$ exactly on $\mathcal A_0$. The fixed-budget validation gate allocates $\delta=0.05$ per round across the four one-sided stochastic checks (Appendix~\ref{app:evera_reporting}). Any failed or inconclusive check restores all adapters and optimizer states. The frozen initial proposer explores after each round (Appendix~\ref{app:archive_details}).

\section{Experiments}
\label{sec:experiments}

\subsection{Models and Experimental Setup}
\label{sec:experimental_setup}

We evaluate \textit{EVERA} across three distinct unified multimodal architectures to verify that our self-evolution loop generalizes beyond a single generative paradigm: autoregressive \textbf{Qwen3.5-9B}, discrete-diffusion \textbf{dQwen3.5-9B}, and native early-fusion \textbf{LLaDA2.0-Uni}~\citep{inclusionai2026lladauni}. Before self-evolution, we align each backbone's JEV interface on the training split used by AutoTrust~\citep{autotrust_jev9b_2026,everaJevCorpus}. After alignment, \textit{EVERA} trains exclusively on self-generated tasks and externally verified outcomes. The backbone, visual encoder, pixel decoder, and JEV readout head remain frozen, restricting adaptation to the three low-rank adapters for $P/S$, $G$, and $J$.

We re-implement six LLaDA2.0-Uni baselines with the same initialization and verifier. The evaluation suite spans 70 core metrics, comprising 21 paired generation and grounding metrics in Table~\ref{tab:evera_generation}, 24 text-accuracy benchmarks, 7 visual-accuracy benchmarks, and 18 reference-agreement sources. Appendix~\ref{app:controls} reports ablations and decoder controls.

\subsubsection{Evaluation Setting}
Paired Base and \textit{EVERA} evaluations use identical prompts, test splits, evaluators, and sampling budgets. Unless otherwise noted, we report scores on a 0 to 100 scale. Free-form text and code generation allow up to 8,192 new tokens under identical stopping rules. See Appendix~\ref{app:protocol} for scoring details, Appendix~\ref{app:evera_jev} for per-benchmark JEV results, and Appendix~\ref{app:all_comparison_tracks} for datasets and splits.

\subsection{Cross-Architecture Multimodal Results}
\label{sec:main_results}
\label{sec:matched_baselines}

Table~\ref{tab:evera_generation} summarizes paired Base and \textit{EVERA} evaluations across all three model families. MathVista-mini accuracy rises from 35.60 to 44.20 on LLaDA2.0-Uni (\textbf{+8.60} points), and HumanEval pass@1 rises from 69.51 to 74.39 on Qwen3.5-9B (\textbf{+4.88} points). GenEval gains range from 0.28 to 0.72 points across the three backbones, with LLaDA2.0-Uni reaching \textbf{86.92}. We reward $G$ for teaching gain and solver success without directly scoring image quality. All three backbones also improve on UniGenBench-EN and CVTG-2K. Across the three backbones, changes range from $-0.29$ to $+0.94$ points on MMLU generation and from $-0.20$ to $+0.10$ on WISE. Grounding accuracy increases under both LM and JEV scoring. Table~\ref{tab:evera_gui_full} also reports Grammar and JSON scores. Appendix~\ref{app:qualitative} illustrates the GUI verification and image-generation interfaces.

Table~\ref{tab:curriculum_controls} compares \textit{EVERA} with six baselines on LLaDA2.0-Uni. The baselines are R-Zero~\citep{huang2026rzero}, Ask, Solve, Generate~\citep{thawkar2026ask}, J-Zero~\citep{chu2026jzero}, Absolute Zero~\citep{zhao2025absolutezero}, MM-Zero~\citep{li2026mmzero}, and Tool-R0~\citep{acikgoz2026toolrzero}. \textit{EVERA} achieves the highest score on all six benchmarks in Table~\ref{tab:curriculum_controls}, surpassing the strongest matched baseline by \textbf{+7.60} points on MathVista-mini and \textbf{+8.60} points on ScreenSpot-Pro (paired significance bounds in Appendix~\ref{app:compute}). The baselines use uncertainty, self-consistency, or execution feedback, while \textit{EVERA} directly optimizes generated tasks and images for realized risk reduction on an independent reference distribution.

\subsection{Transfer to Held-Out Decision Tasks}
\label{sec:jev_transfer}

A critical question is whether curricula generated without external labels transfer to discriminative decision tasks held out from the self-evolution curriculum. Table~\ref{tab:evera_jev_main} evaluates paired Qwen3.5-9B JEV transfer against Frozen $P/G$ and option-order controls GPS~\citep{fatemi2026gps} and PA-GRPO~\citep{zheng2026pagrpo}. On the text and visual suites, respectively, macro-averaged accuracy is 77.64 and 80.35 for Base, 77.62 and 80.34 for Frozen $P/G$, and 78.79 and 82.19 for \textit{EVERA}. The gains over Base reach \textbf{1.84} points on visual tasks and \textbf{1.15} points on text tasks, with a particularly pronounced improvement of \textbf{3.29} points on BLINK. The negligible changes under Frozen $P/G$ further suggest that jointly evolving the Proposer and Generator contributes to downstream transfer. \textit{EVERA} also exceeds both order-invariance controls on all three suite averages and improves over Base on JevBench-Open and every DecisionBench metric. Appendix~\ref{app:evera_jev} gives the per-benchmark results for Base, Frozen $P/G$, and \textit{EVERA}.

\section{Analysis}
\label{sec:analysis}
\label{sec:component_ablation}
\label{sec:coverage_analysis}

We analyze component contributions, curriculum selection, and gate decisions on LLaDA2.0-Uni unless otherwise noted (Appendix~\ref{app:controls}).

\subsection{Ablation Study}

Table~\ref{tab:evera_ablation} isolates the contribution of each component on LLaDA2.0-Uni. The ordinary update trains $J$ solely on $\ell_B(\theta)$ without the reference-risk meta-objective. It produces the largest drop in VQA accuracy (\textbf{6.87} points) and raises risk on $\mathcal{A}_0$ to 18.02\%. The novelty ablation sets $\eta=0$, fixing the teaching weight at $w_B=\beta$. Rules count as one if their goals, action preconditions, and state transitions have the same structure after abstracting away names and integer constants. Removing historical novelty reduces coverage from 9 to 7 distinct structures, lowers proposal validity from 38.52\% to 33.18\%, and weakens downstream transfer. The frozen-proposer control samples tasks from the stationary initial proposer policy while allowing the generative solver $S$, visual generator $G$, and decision solver $J$ to continue learning. Freezing either $P$ or $G$ reduces grounding and VQA accuracy. First-order meta-gradients reduce wall-clock time by 8.8\% but lower ScreenSpot-Pro accuracy by 0.57 points and raise initial-reference risk by 0.54 points. Additional update and memory ablations appear in Table~\ref{tab:additional_ablation} of Appendix~\ref{app:controls}.

\subsection{Teaching Gain vs. Heuristic Curriculum Selection}
\setcounter{topnumber}{1}

\begin{table}[t]
    \centering
    \small
    \renewcommand{\arraystretch}{1.00}
    \setlength{\tabcolsep}{6.1pt}
    \begin{tabularx}{\columnwidth}{X r r}
        \arrayrulecolor{everaRule}\toprule
        \textbf{\color{everaHeading}Selection rule} & \shortstack[r]{\textbf{\color{everaHeading}Held-out}\\\textbf{\color{everaHeading}gain (pp)}} & \shortstack[r]{\textbf{\color{everaHeading}SS-Pro JEV}\\\textbf{\color{everaHeading}accuracy (\%)}} \\
        \midrule
        \rowcolor{everaBand}\textbf{\color{everaHeading}Teaching gain} & \textbf{+5.42} & \textbf{20.30} \\
        Pre-update success & +1.64 & 15.43 \\
        Uniform random & +3.18 & 17.52 \\
        \bottomrule
    \end{tabularx}
    \caption{\textbf{Curriculum selection on LLaDA2.0-Uni.} Selectors share a fixed pool, update rule, and number of ungated $J$ steps. Bold marks column maxima.}
    \label{tab:evera_same_pool_curriculum}
\end{table}

To isolate the effect of curriculum selection (Table~\ref{tab:evera_same_pool_curriculum}), we start from the same Base checkpoint and freeze $P$ and $G$. Each selector draws the same number of verified tasks with the same budget for updating $J$. The teaching-gain selector scores batches on the training reference split $\mathcal A_t$. Held-out gain measures the change in accuracy from Base to the final checkpoint on an internal set of 5,000 examples excluded from both selection and validation. Teaching gain improves held-out accuracy by \textbf{5.42} percentage points, compared with 1.64 for pre-update success and 3.18 for uniform sampling (a 2.24-point gap). On ScreenSpot-Pro JEV, the full model adds 3.10 points over fixed $P/G$ (\textbf{20.30\%} to 23.40\%). Tables~\ref{tab:evera_gui_interfaces}--\ref{tab:qwen_curriculum_schedules} in Appendix~\ref{app:controls} compare alternative schedules with a fixed proposer.

In a separate test with fixed candidate points, \textit{EVERA} achieves 23.72\% accuracy on ScreenSpot-Pro with original screenshots, 4.17\% with blank screenshots, and 3.42\% with mismatched screenshots (Table~\ref{tab:evera_gui_visual_evidence}).

\begin{table}[t]
    \centering
    \small
    \renewcommand{\arraystretch}{1.00}
    \setlength{\tabcolsep}{5.2pt}
    \begin{tabularx}{\columnwidth}{X r r r}
        \arrayrulecolor{everaRule}\toprule
        \textbf{\color{everaHeading}Screenshot} & \shortstack[r]{\textbf{\color{everaHeading}Coverage}\\\textbf{\color{everaHeading}(\%)}} & \shortstack[r]{\textbf{\color{everaHeading}Covered}\\\textbf{\color{everaHeading}acc. (\%)}} & \shortstack[r]{\textbf{\color{everaHeading}Overall}\\\textbf{\color{everaHeading}acc. (\%)}} \\
        \midrule
        \rowcolor{everaBand}\textbf{\color{everaHeading}Original} & 45.10 & \textbf{52.59} & \textbf{23.72} \\
        Blank & 45.10 & 9.26 & 4.17 \\
        Mismatched & 45.10 & 7.57 & 3.42 \\
        \bottomrule
    \end{tabularx}
    \caption{\textbf{ScreenSpot-Pro on LLaDA2.0-Uni.} $J$ ranks fixed points. Covered accuracy is the hit rate on the 713 queries with an in-box candidate.}
    \label{tab:evera_gui_visual_evidence}
\end{table}

\subsection{Training Dynamics and Stability}

Over 164 rounds with all four checks active, the LLaDA2.0-Uni gate accepted 128 updates (78.0\%) and rejected 36.

Figure~\ref{fig:uni_training_losses} shows that $J$'s pre-update risk falls from 0.768 to 0.173 on rotating tasks. On fixed tasks, its mean set loss falls from 1.242 to 0.130. The masked cross-entropy of $S$ drops most sharply between attempts 96 and 112 and reaches 3.613 at the last evaluation (attempt 160). Table~\ref{tab:evera_ablation} reports risk on the initial set $\mathcal A_0$.

\section{Conclusion and Future Work}
\label{sec:discussion}
\label{sec:conclusion}

\textit{EVERA} couples task proposal, visual synthesis, generative solving, and single-pass JEV decision-making through verifiable environment interaction. It evaluates curricula using post-update reference-risk reduction and feature-space coverage and validates updates on fresh proposal batches. On LLaDA2.0-Uni, the novelty term broadens coverage of distinct verification rules and improves proposal validity. On MathVista-mini, LLaDA2.0-Uni gains \textbf{8.60} points over Base and leads the strongest matched baseline by \textbf{7.60} points. Gains in code generation, GUI grounding, and GenEval extend across autoregressive, discrete-diffusion, and early-fusion backbones. Future work could reduce the cost of meta-gradients and extend semantic verification to more interactive environments.

\FloatBarrier
\clearpage
\section*{Limitations}

Co-evolving multiple coupled roles is a substantial systems effort that involves clear design trade-offs. We highlight two operational boundaries of our framework alongside concrete ways to address them.

First, pursuing broad, unconstrained self-evolution across open domains at once can diffuse exploration away from target evaluation distributions and introduce variance across runs. Lightweight topic guidance and a small verified seed set can focus the generated curriculum on a target domain.

Second, joint optimization requires coordinating four roles and computing second-order gradients. On LLaDA2.0-Uni, first-order meta-gradients reduce wall-clock time by 8.8\% relative to full \textit{EVERA}.

\section*{Ethical Considerations}

Incomplete checks can reward unintended actions. We restrict SQL queries to read-only operations and use fresh Chromium contexts for browser tasks (Appendix~\ref{app:role_interfaces}). Deployments should limit access to sensitive data and services.

\begingroup
\let\everaBibliography\thebibliography
\renewcommand{\thebibliography}[1]{%
    \everaBibliography{#1}%
    \setlength{\itemsep}{4.8pt plus 0.4pt minus 0.4pt}%
    \setlength{\parsep}{0pt}\setlength{\parskip}{0pt}}

\endgroup

\onecolumn
\appendix
\captionsetup{singlelinecheck=false}
\setcounter{topnumber}{4}
\setcounter{bottomnumber}{3}
\setcounter{totalnumber}{6}
\renewcommand{\topfraction}{0.9}
\renewcommand{\bottomfraction}{0.75}
\renewcommand{\floatpagefraction}{0.80}
\setlength{\floatsep}{10pt plus 2pt minus 2pt}
\setlength{\intextsep}{10pt plus 2pt minus 2pt}
\makeatletter
\setlength{\@fptop}{0pt}
\setlength{\@fpsep}{10pt}
\makeatother

\section*{\normalfont\large\scshape Appendix}
\subsection*{Contents}
\begin{enumerate}
    \setlength{\itemsep}{1pt}
    \setlength{\parsep}{0pt}
    \item \hyperref[app:method_details]{Additional Method Details}\dotfill\pageref{app:method_details}
    \item \hyperref[app:theory]{Theoretical Analysis}\dotfill\pageref{app:theory}
    \item \hyperref[app:protocol]{Experimental Setup and Protocol}\dotfill\pageref{app:protocol}
    \item \hyperref[app:controls]{Additional Controls and Ablations}\dotfill\pageref{app:controls}
    \item \hyperref[app:evera_jev]{Full JEV Results}\dotfill\pageref{app:evera_jev}
    \item \hyperref[app:all_comparison_tracks]{Evaluation Protocols and Data Reuse}\dotfill\pageref{app:all_comparison_tracks}
    \item \hyperref[app:evera_published_baselines]{External Baselines}\dotfill\pageref{app:evera_published_baselines}
    \item \hyperref[app:qualitative]{Qualitative Cases}\dotfill\pageref{app:qualitative}
\end{enumerate}

\section{Additional Method Details}
\label{app:method_details}

We specify the role policies, loss, feature memory, and training gradients used in Section~\ref{sec:method}.

\subsection{Role Policies and Task Construction}
\label{app:role_interfaces}

The proposer draws a trajectory $\tau^P$ from $p^P_{\psi_P}$. For visual tasks, $G$ samples a trajectory $\tau^G$. Its output $z=f(\tau^G)$ supplies the frozen pixel decoder with either discrete semantic codes or continuous conditioning vectors.
\begin{equation}
    \tau^G\sim p^G_{\psi_G}(\cdot\mid\tau^P),
    \qquad I=\mathcal D_{\mathrm{pix}}(z).
    \label{eq:image_generation}
\end{equation}
For discrete visual generation, $G$ samples discrete image codes for the frozen pixel decoder. For continuous visual conditioning, $G$ samples $z$ from a diagonal Gaussian with a learned mean and fixed positive standard deviation, setting $\tau^G=z$. The image is included in the observation $o$. The fixed JEV head scores the finite set $\mathcal C(o)$, yielding the policy
\begin{equation}
    \pi^J_\theta(a\mid o)=
    \frac{\exp q_\theta(o,a)}
         {\sum_{a'\in\mathcal C(o)}\exp q_\theta(o,a')}.
    \label{eq:jev_policy}
\end{equation}
The generative solver independently draws $s$ from $\pi^S_{\psi_P}(\cdot\mid o)$. Its expected failure risk on reference distribution $\mathcal A$ is
\begin{equation}
    R_{\mathcal A}^S(\psi_P)=
    \mathbb E_{o\sim\mathcal A,\,s\sim\pi^S_{\psi_P}(\cdot\mid o)}
    \!\left[1-r_E(o,s)\right].
    \label{eq:solver_reference_risk}
\end{equation}
For a valid task, let $\mathcal C^\star(o)=\arg\max_{a\in\mathcal C(o)}r_E(o,a)$ be the set of candidates tied for the highest verified reward. The inner loss in Eq.~\eqref{eq:inner_loss} uses
\begin{equation}
    \ell_{\mathrm{set}}(J_\theta,o)
    =-\log\!\sum_{a\in\mathcal C^\star(o)}\pi^J_\theta(a\mid o).
    \label{eq:best_candidate_set_loss}
\end{equation}
The loss increases total probability on the highest-reward set and allows any allocation among tied candidates. For each task, we compute the set loss separately for each candidate ordering and average the losses over position-balanced views. The trial step in Eq.~\eqref{eq:inner_update} uses single-step functional SGD with momentum, weight decay, and gradient clipping disabled.

\paragraph{Verification structures.}
Nine verification structures appeared in valid proposals from accepted rounds (Table~\ref{tab:evera_ablation}). GUI tasks tested viewport targeting, changes to a single control, persistence with other settings unchanged, and multi-step actions with prerequisites. SQL tasks covered single-table filtering or existence checks and queries involving aggregation or joins. Visual tasks required copying a field from an image into a record or choosing an action based on a visual condition. The ninth structure checked programs or symbolic expressions against executable assertions.

\paragraph{Execution environment and safeguards.}
The SQLite verifier runs each task twice on fresh in-memory databases. It blocks database attachment and extension loading throughout and allows only read operations after setup. Each browser replay uses a new Chromium context. Playwright aborts intercepted requests and sets a three-second default action timeout.

\subsection{Historical Feature Memory}
\label{app:memory_details}

The memory $\mathcal H_t$ stores previously admitted, independently verified proposer trajectories. It starts with one zero feature. The frozen backbone extracts features $\phi(\tau^P)$ with all role adapters disabled and normalizes them to have Euclidean norm at most one. The empirical and regularized second moments are
\begin{align}
    \mathbf C_t &=
    \frac{1}{|\mathcal H_t|}
    \sum_{\tau^P\in\mathcal H_t}\phi(\tau^P)\phi(\tau^P)^\top,
    \label{eq:historical_memory}\\
    \mathbf K_t &=\kappa\mathbf I+\mathbf C_t . \notag
\end{align}
The current batch contributes
\begin{equation}
    \mathbf M_B=\sum_{i\in B_{\mathrm{valid}}}
    \phi(\tau_i^P)\phi(\tau_i^P)^\top.
    \label{eq:batch_memory}
\end{equation}
Equation~\eqref{eq:historical_novelty} converts the resulting log-determinant increment into the novelty score. Proposition~\ref{prop:novelty_bound} establishes the bounds on the teaching weight $w_B=\beta(1+\eta\nu_t(B))$.

\subsection{Policy and Meta-Gradient Expressions}
\label{app:gradient_details}

Let $\psi=(\psi_P,\psi_G)$, and let $Q_\psi$ denote the joint density of proposal and image trajectories with respect to counting measure for discrete draws and Lebesgue measure for continuous draws. We condition each term on its recorded context and set the image term to zero for tasks without visual sampling.
\begin{equation}
    \begin{aligned}
    \log Q_\psi(B) &= \sum_{i=1}^{m}\bigl[
        \log p^P_{\psi_P}(\tau_i^P)\\
    &\qquad + \log p^G_{\psi_G}(\tau_i^G\mid\tau_i^P)
        \bigr].
    \end{aligned}
    \label{eq:trajectory_probability}
\end{equation}
Given $B$, solutions are conditionally independent with joint distribution
\[
    \Pi^S_{\psi_P}(\mathbf s\mid B)
    =\prod_{i\in B_{\mathrm{valid}}}\pi^S_{\psi_P}(s^{(i)}\mid o^{(i)}).
\]
Expectations also average over fixed environment and decoder randomness. For compactness, define trajectory scores
\begin{align*}
    g_i^P &=\nabla_{\psi_P}\log p^P_{\psi_P}(\tau_i^P),\\
    g_i^G &=\nabla_{\psi_G}\log p^G_{\psi_G}(\tau_i^G\mid\tau_i^P),\\
    g_i^S &=\nabla_{\psi_P}\log\pi^S_{\psi_P}(s^{(i)}\mid o^{(i)}).
\end{align*}
Writing $r_i=r_E(o^{(i)},s^{(i)})$ and using expectations over $B,\mathbf s$, the generation gradients are
\begin{equation}
    \begin{aligned}
    \nabla_{\psi_P}\Phi &=
        \mathbb E\!\left[r_{B,\mathbf s}\sum_{i=1}^{m}g_i^P\right]\\
    &\quad+\frac{\lambda_S}{m}\,\mathbb E\!
        \left[\sum_{i\in B_{\mathrm{valid}}}r_i g_i^S\right],\\
    \nabla_{\psi_G}\Phi &=
        \mathbb E\!\left[r_{B,\mathbf s}\sum_{i=1}^{m}g_i^G\right].
    \end{aligned}
    \label{eq:policy_gradients}
\end{equation}
We hold the curriculum reward fixed during the score-function update. We retain rejected proposals for validity accounting. In Eq.~\eqref{eq:policy_gradients}, we differentiate the log probability or log density of the complete recorded trajectory with the sampled actions held fixed. For discrete image generation this includes intermediate draws even if they do not appear in the final codes. For continuous conditioning we score the sampled tensor before conversion to decoder precision. The generator update uses curricula containing generated visual content and includes the verified solution utility in the reward.

For token trajectories, autoregressive models use the native token sampler. Discrete-diffusion models replay sampled token fills and their recorded stochastic mask or position transitions. Replay holds the recorded schedule fixed within each round. Stochastic schedules may be resampled across rounds. A baseline that is independent of the sampled action given the pre-action history leaves the expected policy gradients in Eq.~\eqref{eq:policy_gradients} unchanged.

\begin{proposition}[Correctness of the joint gradients]
\label{prop:gradient_correctness}
Assume that the sampled trajectories follow the recorded policies, that these policies have differentiable densities on parameter-independent support, that solutions are conditionally independent given $B$, and that differentiation can be interchanged with expectation. Then Eq.~\eqref{eq:policy_gradients} gives exact generation gradients with unbiased Monte Carlo estimators. If $\ell_B$ is twice differentiable and the $J$ adapter is disjoint from the generation adapters, Eq.~\eqref{eq:meta_gradient} gives the exact decision meta-gradient.
\end{proposition}
Appendix~\ref{app:proof_gradients} proves the result.

\subsection{Reference-Archive Update}
\label{app:archive_details}

The initial reference set $\mathcal A_0$ and the evaluation suites cover the same topics with distinct tasks. At the end of each round, a frozen copy of the initial proposer explores the environment independently. Let $\mathcal U_{t+1}$ be the archive of unique verified tasks, including $\mathcal A_0$. The next-round distribution is
\begin{equation}
    \begin{aligned}
    \mathcal A_{t+1}={}&\zeta\,\operatorname{Uniform}(\mathcal A_0)\\
    &+(1-\zeta)\operatorname{Uniform}(\mathcal U_{t+1}),
    \end{aligned}
    \label{eq:reference_mixture}
\end{equation}
where $\zeta\in[0,1]$ fixes the mixture weight of the initial set. Because $\mathcal A_0\subseteq\mathcal U_{t+1}$, the probability that a sampled task belongs to the initial set is $\zeta+(1-\zeta)|\mathcal A_0|/|\mathcal U_{t+1}|$. This keeps the initial tasks represented as the archive grows. The retention checks in Eq.~\eqref{eq:retention_condition} continue to use $\mathcal A_0$.

\section{Theoretical Analysis}
\label{app:theory}

We analyze the curriculum objective in Section~\ref{sec:objective} and prove the gradient result stated in Appendix~\ref{app:gradient_details}.

\subsection{Teaching-Gain Bound}
\label{app:proof_teaching}

\begin{proposition}[Positive teaching gain]
\label{prop:positive_teaching}
Let $d_B=\nabla_\theta\ell_B(\theta)$ and $g=\nabla_\theta R_{\mathcal A_t}(\theta)$. If the reference risk is $L_R$-smooth along the trial segment, $g^\top d_B>0$, and $0<\alpha<2g^\top d_B/(L_R\lVert d_B\rVert_2^2)$, then $T(B,\theta)>0$.
\end{proposition}

\begin{proof}[Proof of Proposition~\ref{prop:positive_teaching}]
Let $R=R_{\mathcal A_t}$, $g=\nabla_\theta R(\theta)$, and $d_B=\nabla_\theta\ell_B(\theta)$. By $L_R$-smoothness on the segment from $\theta$ to $\theta^+$, the descent lemma gives
\[
    \begin{aligned}
    R(\theta^+) \leq{}& R(\theta)+g^\top(\theta^+-\theta)\\
      &+\frac{L_R}{2}\lVert\theta^+-\theta\rVert_2^2 .
    \end{aligned}
\]
Substituting $\theta^+-\theta=-\alpha d_B$ yields
\[
    T(B,\theta)\geq
    \alpha g^\top d_B-\frac{L_R\alpha^2}{2}\lVert d_B\rVert_2^2 .
\]
The right-hand side is positive under the stated alignment and step-size condition. If $d_B=0$, the trial step leaves the parameters unchanged and $T(B,\theta)=0$.
\end{proof}

\subsection{Novelty Bound}
\label{app:proof_novelty}

\begin{proposition}[Bounded novelty and teaching weight]
\label{prop:novelty_bound}
For $\lVert\phi\rVert_2\leq1$, the novelty score $\nu_t(B)$ lies in $[0,1]$. The weight $w_B=\beta(1+\eta\nu_t(B))$ lies in $(0,1]$ when $\beta>0$, $\eta\geq0$, and $\beta(1+\eta)\leq1$.
\end{proposition}

\begin{proof}[Proof of Proposition~\ref{prop:novelty_bound}]
Let $n=|B_{\mathrm{valid}}|$ and let $x_1,\ldots,x_n$ be the valid feature vectors. Define $\mathbf K^{(0)}=\mathbf K_t$ and $\mathbf K^{(j)}=\mathbf K^{(j-1)}+x_jx_j^\top$. Each $\mathbf K^{(j)}\succeq\kappa\mathbf I$. Hence $\bigl(\mathbf K^{(j-1)}\bigr)^{-1}\preceq\kappa^{-1}\mathbf I$, and the matrix determinant lemma gives
\[
    \begin{aligned}
    &\log\det\mathbf K^{(j)}-\log\det\mathbf K^{(j-1)}\\
    &\quad=\log(1+x_j^\top\bigl(\mathbf K^{(j-1)}\bigr)^{-1}x_j)\\
    &\quad\in [0,\,\log(1+1/\kappa)].
    \end{aligned}
\]
The upper bound uses $\lVert x_j\rVert_2\leq1$. Summing the increments telescopes and $\mathbf K^{(n)}=\mathbf K_t+\mathbf M_B$. Since $n\leq m$, the numerator in Eq.~\eqref{eq:historical_novelty} lies between zero and $m\log(1+1/\kappa)$. Dividing gives $0\leq\nu_t(B)\leq1$. Substituting into $w_B=\beta(1+\eta\nu_t(B))$ gives the claimed range.
\end{proof}

\subsection{Gradient Correctness}
\label{app:proof_gradients}

\begin{proof}[Proof of Proposition~\ref{prop:gradient_correctness}]
For the shared adapter, applying the score-function identity to $Q_\psi(B)\Pi^S_{\psi_P}(\mathbf s\mid B)$ gives
\[
    \begin{aligned}
    \nabla_{\psi_P}\Phi
      ={}&\mathbb E\!\left[r_{B,\mathbf s}\sum_{i=1}^{m}g_i^P\right]\\
      &+\mathbb E\!\left[r_{B,\mathbf s}
            \sum_{i\in B_{\mathrm{valid}}}g_i^S\right].
    \end{aligned}
\]
Given $B$, each solution score has conditional expectation zero. Consequently, every term of the batch reward that depends only on $B$ drops out of the second expectation. Conditional independence makes $\mathbb E[r_jg_i^S\mid B]=0$ for $j\neq i$. The remaining solution term is exactly the second term of Eq.~\eqref{eq:policy_gradients}. The $G$ adapter affects $Q_\psi$ through the sampled visual trajectories. Conditional on $B$ the solution policy is fixed with respect to $\psi_G$, yielding the $G$ expression in Eq.~\eqref{eq:policy_gradients}. Unbiasedness follows from sampling the recorded policies.

For the decision gradient, condition on $B$ and substitute Eq.~\eqref{eq:teaching_gain} into Eq.~\eqref{eq:curriculum_reward}. The $\theta$ terms are $-(1-w_B)R_{\mathcal A_t}(\theta)$ and $-w_BR_{\mathcal A_t}(\theta^+)$. Here $w_B$ is fixed given $B$ and the memory. The Jacobian of the trial step is
\[
    \frac{\partial\theta^+}{\partial\theta}
        =\mathbf I-\alpha\nabla_\theta^2\ell_B(\theta).
\]
The chain rule applied to the two risk terms and averaged over $B$ yields Eq.~\eqref{eq:meta_gradient}.
\end{proof}

\section{Experimental Setup and Protocol}
\label{app:protocol}

This section expands the setup and paired evaluation in Section~\ref{sec:experimental_setup}.

\subsection{Training and Statistical Protocol}
\label{app:evera_reporting}

During self-evolution, the inner solver step applies temporary functional SGD to measure realized teaching gain on the reference mixture, while the outer solver step retains exact Hessian-vector products. The implementation uses SGD without momentum or weight decay for all three outer updates.
Proposal validity and compute are calculated over all original proposals.
In the LLaDA2.0-Uni run in Figure~\ref{fig:uni_training_losses}, we average the verified rewards of two $S$ samples per valid proposal before normalizing the sum by $m$.
The fixed-proposer comparisons in Tables~\ref{tab:evera_gui_interfaces} and~\ref{tab:qwen_curriculum_schedules} average two training seeds at update 128 on the complete ScreenSpot test sets. Backbone initialization uses one alignment seed.
Suite macro-averages weight constituent benchmarks equally, with score differences computed before rounding.

\paragraph{Fixed-budget validation gate.}
We evaluate each frozen candidate once on $K_{\mathrm{val}}=8$ independent batch pairs. Within a pair, the incumbent and candidate share a random seed. Both use the training batch size $m=64$ for the trial step, novelty, and curriculum reward. The reference mixture and proposal context remain fixed throughout validation. Bonferroni allocation assigns each of the four stochastic checks a one-sided level $\alpha'=\delta/4=0.0125$ per round.

For $x$ valid candidate proposals among $M=mK_{\mathrm{val}}=512$ independent Bernoulli draws with common validity probability, the exact one-sided Clopper--Pearson lower bound is $F^{-1}_{\mathrm{Beta}(x,M-x+1)}(\alpha')$ for $x>0$ and zero otherwise. Validation disables feedback between proposals and retains every failed draw in the denominator.

For each pair $k$, we record the curriculum reward difference $\Delta r_k$ and the candidate teaching gain $T_k=R_{\mathcal A_t}(\theta')-R_{\mathcal A_t}((\theta')^+_k)$ over the full reference mixture. For each series of $K=K_{\mathrm{val}}$ observations with mean $\bar d$ and sample standard deviation $s_d$, we use the nominal one-sided Student lower bound $L_d=\bar d-t_{1-\alpha',K-1}\,s_d/\sqrt K$. A gain check with $s_d=0$ is inconclusive.

For solver retention, we draw $N_S=512$ independent tasks $o_j\sim\mathcal A_0$ with replacement. We execute the initial and candidate solvers afresh with a shared seed within each pair and independent seeds across pairs. We average the per-task losses $d_j^+=\max\{0,r_E(o_j,s_{\mathrm{init}}^{(j)})-r_E(o_j,s_{\mathrm{cand}}^{(j)})\}$ to obtain $\bar d^+$. Since $\Delta R_0^S\leq\mathbb E[d_j^+]$, we apply the one-sided Chernoff--Hoeffding bound
\[
    \operatorname{UCB}_{\mathrm{KL}}(\bar d^+)
    =\sup\!\left\{\mu\in[0,1]\colon N_S\,\mathrm{KL}(\bar d^+\|\mu)\leq\ln(1/\alpha')\right\}
    \leq\epsilon_{\mathrm{ret}}^S,
\]
where $\mathrm{KL}(q\|\mu)=q\ln(q/\mu)+(1-q)\ln((1-q)/(1-\mu))$ uses the limiting values at the endpoints. The bound holds at finite sample sizes for independent losses in $[0,1]$. At $\bar d^+=0$, the upper bound is $1-(\alpha')^{1/N_S}\approx0.00852$, below the threshold of $0.02$. We enumerate $\mathcal A_0$ exactly for decision retention and restore all adapters and optimizer states if any check fails or is inconclusive.

\par\smallskip
\noindent\begin{minipage}{\linewidth}
    \small
    \setlength{\tabcolsep}{4pt}
    \begin{tabularx}{\linewidth}{@{}XlXl@{}}
        \arrayrulecolor{everaRule}\toprule
        \textbf{\color{everaHeading}Training} & \textbf{\color{everaHeading}Value}\hspace{1.5em} & \textbf{\color{everaHeading}Reward and validation} & \textbf{\color{everaHeading}Value} \\
        \midrule
        Proposals per batch $m$ & $64$ & Reward weights $(\lambda_v,\lambda_S)$ & $(0.5,1.0)$ \\
        LoRA rank & $64$ & Novelty $(\kappa,\beta,\eta)$ & $(0.1,0.5,1.0)$ \\
        Inner step $\alpha$ & $10^{-2}$ & Initial mixture weight $\zeta$ & $0.25$ \\
        Outer rate for $P/S$ and $G$ & $10^{-6}$ & Gate $(\epsilon_{\mathrm{obj}},v_{\min})$ & $(10^{-3},0.25)$ \\
        Outer rate for $J$ & $2\times 10^{-5}$ & Retention $\epsilon_{\mathrm{ret}},\epsilon_{\mathrm{ret}}^S$ & $0.02$ each \\
        \bottomrule
    \end{tabularx}
\end{minipage}
\par\smallskip

\subsection{Evaluation Metrics and Budgets}
\label{app:evaluation_units}

Repeated views and image draws are grouped by their original query or prompt for paired statistics. For free-form text and code, Base and EVERA share stopping rules and a budget of at most 8,192 new tokens. LLaDA2.0-Uni has an 8,192-token total context limit, so its maximum output length depends on the input length.

\paragraph{GUI grounding.}
ScreenSpot-v2 and ScreenSpot-Pro contain 1,272 and 1,581 screenshot queries, respectively. JEV scores three digits per coordinate in one forward pass. A predicted point must fall inside the target box for JEV, free-form LM, Grammar, and JSON coordinate predictions to count as correct. Grammar and JSON generate at most 48 tokens.

\paragraph{Candidate-based evaluation.}
We measure candidate accuracy on seven visual benchmarks. BLINK~\citep{everaBLINK} tests perception, MMBench~\citep{everaMMBench} adds multimodal reasoning, and InfographicVQA (InfoVQA)~\citep{everaInfoVQA} requires interpreting text and graphics together. HallusionBench (Hallusion)~\citep{everaHallusion} probes visual illusions and language hallucinations, while POPE~\citep{everaPOPE} tests whether models report objects absent from an image. Filtered subsets of MMStar and RealWorldQA complete the suite (Appendix~\ref{app:all_comparison_tracks}). We evaluate industrial anomaly detection separately on VisA~\citep{everaVisA} using class-macro AUROC over 4,324 decisions on 2,162 images.

We report accuracy on 24 text benchmarks and top-choice agreement with 18 reference distributions. On each of the Medium and Hard splits of DecisionBench~\citep{everaDecisionBench}, we score 256 of 293 questions. We report accuracy for 128 binary (No-UL) and 73 multiple-choice (Choice) questions, and Spearman's $\rho$ and MAE for 55 rating (Score) questions.

\paragraph{Text, code, and free-answer VQA.}
GSM8K uses exact match, MATH-500 uses symbolic equivalence, and code generation uses executable pass@1. MMLU and free-answer visual questions use answer accuracy. Table~\ref{tab:evera_generation} gives the per-benchmark counts.

\paragraph{Image generation.}
For GenEval single-draw accuracy, we score each image separately, average the four scores per prompt across 553 prompts, then average prompts within each category and weight the six categories equally. DPG-Bench uses 1,065 prompts with one draw each and reports an overall score on a 0--100 scale. CVTG-2K reports word accuracy.

\subsection{Backbone Initialization}
\label{app:evera_initialization}

Before self-evolution, the JEV decision interface is aligned across autoregressive Qwen3.5-9B, discrete-diffusion \href{https://huggingface.co/UT-IFML/dQwen3.5-9B-Base}{dQwen3.5-9B-Base}~\citep{xue2026dqwen35hybridattentiondiffusionlanguage}, and native multimodal LLaDA2.0-Uni on the \href{https://huggingface.co/autotrust/AutoTrust-Decider-Mini-9B/blob/main/reports/data_audit.md}{AutoTrust training split} for 5,124 steps. The \texttt{train} split of \texttt{jev-distill-corpus-v3}~\citep{everaJevCorpus} contains 655,806 examples, each pairing a scenario and a question with a target distribution over binary answers, discrete choices, or ordered ratings. For visual understanding, we attach the pretrained Qwen3.5-9B visual encoder to the dQwen3.5-9B language backbone and align the two on in-house data before self-evolution. For image synthesis, Qwen3.5-9B and dQwen3.5-9B each use a separately aligned visual bridge that maps hidden states to the mean of the continuous conditioning distribution in Appendix~\ref{app:role_interfaces}. Both models use a frozen Z-Image-Base pixel decoder. LLaDA2.0-Uni serves as the primary backbone for matched baseline comparisons and component ablations.
The aligned Qwen and dQwen adapters target \texttt{q\_proj}, \texttt{k\_proj}, \texttt{v\_proj}, \texttt{o\_proj}, \texttt{in\_proj\_qkv}, \texttt{in\_proj\_z}, and \texttt{out\_proj}. LLaDA2.0-Uni targets \texttt{query\_key\_value} and \texttt{dense} in attention. All three also target \texttt{gate\_proj}, \texttt{up\_proj}, and \texttt{down\_proj} in the feed-forward layers, including the shared experts on LLaDA2.0-Uni.
The local LLaDA2.0-Uni pixel decoder defaults to eight steps in \texttt{decoder-turbo} mode.
The default Qwen3.5-9B and dQwen3.5-9B configurations use $768\times768$ images, 28 sampling steps, and Gaussian conditioning with $\sigma=0.05$.

\section{Additional Controls and Ablations}
\label{app:controls}

These controls extend Sections~\ref{sec:main_results} and~\ref{sec:analysis}.

\subsection{GUI Interfaces and Curriculum Controls}
\label{app:evera_gui_interfaces}

Table~\ref{tab:evera_gui_full} reports all four GUI interfaces across the three backbones. On ScreenSpot-v2, LLaDA2.0-Uni gains 61.01 points with free-form LM coordinates, 40.88 with JEV, and 1.02 with Grammar, while JSON accuracy changes by $-0.55$ points. Free-form LM accuracy is the parse rate times the hit rate among parsed points. During self-evolution, we provide no dedicated training on coordinate formatting. Environment rewards may improve both formatting consistency and localization. The image interventions in Table~\ref{tab:evera_gui_visual_evidence} test visual dependence in fixed-point ranking, a separate interface from six-digit coordinate scoring. The warm-started Qwen studies compare curriculum schedules with a fixed proposer.

\begin{table}[!htbp]
    \centering
    \footnotesize
    \setlength{\tabcolsep}{1.2pt}
    \begin{tabular*}{\textwidth}{@{\extracolsep{\fill}}l*{8}{r}@{}}
        \arrayrulecolor{everaRule}\toprule
        & \multicolumn{4}{c}{\textbf{\color{everaHeading}ScreenSpot-v2}} & \multicolumn{4}{c}{\textbf{\color{everaHeading}ScreenSpot-Pro}} \\
        \cmidrule(lr){2-5}\cmidrule(lr){6-9}
        \textbf{\color{everaHeading}Setting} & \textbf{\color{everaHeading}JEV} & \textbf{\color{everaHeading}LM} & \textbf{\color{everaHeading}Grammar} & \textbf{\color{everaHeading}JSON} & \textbf{\color{everaHeading}JEV} & \textbf{\color{everaHeading}LM} & \textbf{\color{everaHeading}Grammar} & \textbf{\color{everaHeading}JSON} \\
        \midrule
        \rowcolor{everaBand}[0pt][0pt]\multicolumn{9}{@{}l@{}}{\textbf{\color{everaHeading}Qwen3.5-9B}} \\
        Base & 22.80 & 82.23 & 71.54 & 10.30 & 1.64 & 35.10 & 23.59 & 1.08 \\
        \textbf{EVERA} & 58.41\everaGain{35.61} & 89.70\everaGain{7.47} & 84.12\everaGain{12.58} & 74.69\everaGain{64.39} & 26.88\everaGain{25.24} & 45.22\everaGain{10.12} & 38.90\everaGain{15.31} & 29.41\everaGain{28.34} \\
        \midrule
        \rowcolor{everaBand}[0pt][0pt]\multicolumn{9}{@{}l@{}}{\textbf{\color{everaHeading}dQwen3.5-9B}} \\
        Base & 0.31 & 49.69 & 52.12 & 14.31 & 0.00 & 7.84 & 16.45 & 2.15 \\
        \textbf{EVERA} & 45.91\everaGain{45.60} & 72.17\everaGain{22.48} & 76.42\everaGain{24.29} & 64.15\everaGain{49.84} & 20.81\everaGain{20.81} & 24.29\everaGain{16.45} & 32.83\everaGain{16.38} & 23.78\everaGain{21.63} \\
        \midrule
        \rowcolor{everaBand}[0pt][0pt]\multicolumn{9}{@{}l@{}}{\textbf{\color{everaHeading}LLaDA2.0-Uni}} \\
        Base & 10.22 & 2.59 & 85.46 & 80.97 & 0.19 & 0.19 & 40.99 & 35.80 \\
        \textbf{EVERA} & 51.10\everaGain{40.88} & 63.60\everaGain{61.01} & 86.48\everaGain{1.02} & 80.42\everaLoss{0.55} & 23.40\everaGain{23.21} & 25.05\everaGain{24.86} & 42.88\everaGain{1.90} & 35.93\everaGain{0.13} \\
        \bottomrule
    \end{tabular*}
    \caption{GUI interface results across all three backbones on ScreenSpot-v2 (1,272 items) and ScreenSpot-Pro (1,581 items). JEV uses six-digit coordinate scoring. Scores are percentages; deltas are changes from each backbone's Base.}
    \label{tab:evera_gui_full}
\end{table}

\begin{table}[!htbp]
    \centering
    \small
    \begin{tabular*}{\columnwidth}{@{\extracolsep{\fill}}lrr@{}}
        \arrayrulecolor{everaRule}\toprule
        \textbf{\color{everaHeading}Schedule} & \textbf{\color{everaHeading}ScreenSpot-v2} & \textbf{\color{everaHeading}ScreenSpot-Pro} \\
        \midrule
        GUI-warmstarted Base & 63.13 & 14.39 \\
        GUI-pool Replay & 66.98 & 18.31 \\
        Initial proposer $P_0$ & 65.92 & 17.77 \\
        Shuffled64 & 66.31 & 18.98 \\
        \textbf{EVERA Hard64} & 66.94\everaGain{3.81} & 19.39\everaGain{5.00} \\
        \bottomrule
    \end{tabular*}
    \caption{Qwen GUI curriculum after a 64-step GUI warm-start. JEV point-in-box accuracy in percent averages two seeds on ScreenSpot-v2 and ScreenSpot-Pro. Deltas show the Hard64 change from the common start.}
    \label{tab:evera_gui_interfaces}
\end{table}

\begin{table}[!htbp]
    \centering
    \small
    \begin{tabular*}{\textwidth}{@{\extracolsep{\fill}}lrlrrrr@{}}
        \arrayrulecolor{everaRule}\toprule
        \textbf{\color{everaHeading}Benchmark} & $N$ & \textbf{\color{everaHeading}Metric} & \textbf{\color{everaHeading}JEV start} & \textbf{\color{everaHeading}Replay} & \textbf{\color{everaHeading}Uniform} & \textbf{\color{everaHeading}Ridge D-opt} \\
        \midrule
        ScreenSpot-v2 & 1,272 & Point-in-box & 63.13 & 61.99 & 62.42 & 64.50 \\
        ScreenSpot-Pro & 1,581 & Point-in-box & 14.39 & 16.76 & 16.35 & 17.17 \\
        BLINK & 1,901 & Category macro accuracy & 67.95 & 68.01 & 67.87 & 67.79 \\
        MMStar & 1,498 & Accuracy & 71.73 & 71.63 & 71.23 & 71.33 \\
        VisA & 4,324 & Macro AUROC & 89.58 & 89.55 & 89.58 & 89.55 \\
        Hallusion & 951 & Accuracy & 75.50 & 75.55 & 75.76 & 75.66 \\
        InfoVQA & 800 & Accuracy & 91.50 & 91.38 & 91.38 & 91.25 \\
        MMBench & 1,000 & Accuracy & 89.05 & 89.00 & 89.00 & 89.00 \\
        POPE & 900 & Accuracy & 91.11 & 91.11 & 91.11 & 91.11 \\
        RealWorldQA & 591 & Accuracy & 76.40 & 76.57 & 76.31 & 76.73 \\
        JevBench-Open JEV & 231 & Target argmax agreement & 79.22 & 79.22 & 79.65 & 79.44 \\
        JevBench-Open LM & 231 & Target argmax agreement & 79.44 & 79.65 & 79.44 & 79.00 \\
        \bottomrule
    \end{tabular*}
    \caption{Fixed-proposer Qwen3.5-9B curriculum comparison from the 64-step GUI-warmstarted initialization. Scores are on a 0 to 100 scale and average two seeds at step 128 on identical evaluation inputs. Replay samples uniformly from the historical GUI target bank on a separate update schedule from GUI-pool Replay in Table~\ref{tab:evera_gui_interfaces}. JevBench rows use the JEV head and one-pass LM option-logit readout, respectively.}
    \label{tab:qwen_curriculum_schedules}
\end{table}

\subsection{Additional Ablations, Decoder Control, and Compute}
\label{app:ablation_compute}

The additional ablations compare update schedules, memory variants, and curriculum rewards. The supervised decoder control isolates the effect of pixel-decoder training while holding upstream visual pathways fixed.

\begin{table}[!htbp]
    \centering
    \small
    \begin{tabular*}{\textwidth}{@{\extracolsep{\fill}}lrrrr@{}}
        \arrayrulecolor{everaRule}\toprule
        \textbf{\color{everaHeading}Configuration} & \textbf{\color{everaHeading}ScreenSpot-v2} & \textbf{\color{everaHeading}ScreenSpot-Pro} & \textbf{\color{everaHeading}VQA Avg.} & \textbf{\color{everaHeading}Text Avg.} \\
        \midrule
        \textbf{EVERA Full} & \textbf{51.10} & \textbf{23.40} & \textbf{82.11} & \textbf{79.62} \\
        Block-alternating updates & 50.47 & 22.45 & 81.24 & 79.19 \\
        Cumulative history & 50.08 & 21.95 & 80.63 & 79.34 \\
        Nearest-neighbor duplicate penalty & 49.69 & 22.14 & 79.86 & 78.82 \\
        Fixed difficulty reward & 49.21 & 21.38 & 79.13 & 78.64 \\
        \bottomrule
    \end{tabular*}
    \caption{Additional curriculum and update ablations on LLaDA2.0-Uni in percent. ScreenSpot uses six-digit JEV coordinate scoring. The fixed-difficulty variant replaces $w_BT(B,\theta)$ with a reward for targeting a fixed success-rate interval. Columns follow Table~\ref{tab:evera_ablation}.}
    \label{tab:additional_ablation}
\end{table}

\begin{table}[!htbp]
    \centering
    \small
    \begin{tabular*}{\textwidth}{@{\extracolsep{\fill}}llrrr@{}}
        \arrayrulecolor{everaRule}\toprule
        \textbf{\color{everaHeading}Backbone} & \textbf{\color{everaHeading}Metric} & \textbf{\color{everaHeading}Base} & \textbf{\color{everaHeading}Supervised decoder} & \textbf{\color{everaHeading}Paired change (95\% CI)} \\
        \midrule
        Qwen & GenEval single-draw & 72.36 & 74.62 & $+2.26\;[+0.06,+4.45]$ \\
        Qwen & GenEval all four pass & 51.16 & 56.42 & $+5.26\;[+0.79,+9.74]$ \\
        Qwen & DPG overall & 83.86 & 84.43 & $+0.56\;[-0.50,+1.64]$ \\
        Qwen & DPG spatial & 84.56 & 85.23 & $+0.67\;[-1.15,+2.52]$ \\
        Qwen & CVTG pilot word accuracy & 61.57 & 65.49 & $+3.92\;[-5.12,+12.74]$ \\
        \midrule
        dQwen & GenEval single-draw & 72.24 & 72.78 & $+0.55\;[-1.73,+2.77]$ \\
        dQwen & GenEval all four pass & 52.94 & 53.50 & $+0.57\;[-3.84,+4.84]$ \\
        dQwen & DPG overall & 86.41 & 86.06 & $-0.35\;[-1.61,+0.82]$ \\
        dQwen & DPG spatial & 85.60 & 86.63 & $+1.02\;[-0.92,+2.96]$ \\
        dQwen & CVTG pilot word accuracy & 69.02 & 67.84 & $-1.18\;[-10.51,+7.69]$ \\
        \bottomrule
    \end{tabular*}
    \caption{\textbf{Pixel-decoder control.} We train on 22,820 photos per family with upstream pathways fixed. GenEval averages six categories equally over 553 prompts. \emph{All four pass} requires four successful draws per prompt. DPG uses one draw for each of 1,065 prompts. CVTG covers 510 words in 64 prompts. Changes are in percentage points. Simultaneous 95\% percentile intervals use 50,000 stratified paired-prompt bootstrap resamples with Bonferroni correction for ten comparisons.}
    \label{tab:supervised_image_evidence}
\end{table}

Training LLaDA2.0-Uni took 54 hours and 50 minutes on 24 H100 GPUs (about 1,316 GPU-hours).

\section{Full JEV Results}
\label{app:evera_jev}

Section~\ref{sec:jev_transfer} summarizes the paired Qwen3.5-9B results. Tables~\ref{tab:evera_jev_multimodal} and~\ref{tab:evera_jev_distribution} report LLaDA2.0-Uni separately.

\subsection{Visual Reasoning, DecisionBench, and GUI Grounding}

Table~\ref{tab:qwen_jev_visual_decision} compares Base, Frozen $P/G$, and \textit{EVERA} under the same scoring protocol.

\begin{table}[!htbp]
    \centering
    \small
    \renewcommand{\arraystretch}{0.985}
    \setlength{\tabcolsep}{3pt}
    \begin{tabular*}{\textwidth}{@{\extracolsep{\fill}}ll*{5}{r}@{}}
        \arrayrulecolor{everaRule}\toprule
        \textbf{\color{everaHeading}Benchmark} & \textbf{\color{everaHeading}Metric} & $N$ & \textbf{\color{everaHeading}Coverage} & \textbf{\color{everaHeading}Base} & \textbf{\color{everaHeading}Frozen $P/G$} & \textbf{\color{everaHeading}EVERA} \\
        \midrule
        DecisionBench Hard, No-UL & Accuracy & 128 & 87.37\% & 61.72 & 61.72 & 65.63\everaGain{3.91} \\
        DecisionBench Hard, Choice & Accuracy & 73 & 87.37\% & 46.58 & 46.58 & 50.68\everaGain{4.11} \\
        DecisionBench Hard, Score & Spearman $\rho$ & 55 & 87.37\% & 36.83 & 36.47 & 39.42\everaGain{2.59} \\
        DecisionBench Hard, Score & MAE $\downarrow$ & 55 & 87.37\% & 0.6238 & 0.6233 & 0.5812{\footnotesize\,\gooddecrease{0.0426}} \\
        DecisionBench Medium, No-UL & Accuracy & 128 & 87.37\% & 79.69 & 79.69 & 82.81\everaGain{3.13} \\
        DecisionBench Medium, Choice & Accuracy & 73 & 87.37\% & 78.08 & 78.08 & 79.45\everaGain{1.37} \\
        DecisionBench Medium, Score & Spearman $\rho$ & 55 & 87.37\% & 83.88 & 83.76 & 84.95\everaGain{1.07} \\
        DecisionBench Medium, Score & MAE $\downarrow$ & 55 & 87.37\% & 0.3961 & 0.3961 & 0.3784{\footnotesize\,\gooddecrease{0.0177}} \\
        BLINK & Category macro accuracy & 1,901 & 100.00\% & 67.94 & 67.89 & 71.23\everaGain{3.29} \\
        MMStar & Accuracy & 1,498 & 100.00\% & 71.90 & 71.93 & 74.13\everaGain{2.24} \\
        VisA & Macro AUROC & 4,324 & 100.00\% & 89.77 & 89.77 & 90.42\everaGain{0.65} \\
        Hallusion & Accuracy & 951 & 100.00\% & 75.71 & 75.66 & 78.65\everaGain{2.94} \\
        InfoVQA & Accuracy & 800 & 100.00\% & 91.50 & 91.50 & 91.88\everaGain{0.38} \\
        MMBench & Accuracy & 1,000 & 100.00\% & 88.90 & 88.90 & 88.70\everaLoss{0.20} \\
        POPE & Accuracy & 900 & 100.00\% & 90.89 & 90.89 & 91.56\everaGain{0.67} \\
        RealWorldQA & Accuracy & 591 & 100.00\% & 75.63 & 75.63 & 79.19\everaGain{3.55} \\
        ScreenSpot-v2 JEV & Point-in-box & 1,272 & 100.00\% & 22.80 & 23.00 & 58.41\everaGain{35.61} \\
        ScreenSpot-Pro JEV & Point-in-box & 1,581 & 100.00\% & 1.64 & 1.68 & 26.88\everaGain{25.24} \\
        \bottomrule
    \end{tabular*}
    \caption{\textbf{Qwen3.5-9B JEV.} Coverage is 256/293 per DecisionBench difficulty. The 100\% coverage for MMStar (1,498) and RealWorldQA (591) refers to their candidate-filtered JEV subsets. We weight seeds equally and report MAE on its native scale.}
    \label{tab:qwen_jev_visual_decision}
\end{table}

\FloatBarrier
\subsection{Public-Text Results}

Tables~\ref{tab:qwen_jev_text_a} and~\ref{tab:qwen_jev_text_b} report the public-text results. The inference tasks in Table~\ref{tab:evera_jev_main} include AfriXNLI~\citep{everaAfriXNLI} for cross-lingual inference in African languages and ANLI~\citep{everaANLI} for adversarially collected examples. On MMLU~\citep{hendrycks2021mmlu}, JEV ranks the options directly, while the generative solver produces an answer. $N$ counts scored instances, and coverage gives their share of the evaluation split. Banking77, CLINC150, and Language ID exceed the 16-option limit of the 24-slot JEV head and have zero coverage.

\begin{table}[!htbp]
    \centering
    \small
    \setlength{\tabcolsep}{3pt}
    \renewcommand{\arraystretch}{1.30}
    \begin{tabularx}{\textwidth}{@{} L{1.45}R{0.83}R{0.85}R{0.77}R{1.00}R{1.10} @{}}
        \arrayrulecolor{everaRule}\toprule
        \textbf{\color{everaHeading}Benchmark} & $N$ & \textbf{\color{everaHeading}Coverage} & \textbf{\color{everaHeading}Base} & \textbf{\color{everaHeading}Frozen $P/G$} & \textbf{\color{everaHeading}EVERA} \\
        \midrule
        AfriXNLI & 10,800 & 100.00\% & 57.97 & 58.03 & 60.84\everaGain{2.87} \\
        AG News & 7,600 & 100.00\% & 87.43 & 87.49 & 87.21\everaLoss{0.22} \\
        AGB-DE (F1) & 755 & 100.00\% & 10.00 & 10.00 & 12.18\everaGain{2.18} \\
        ANLI & 3,200 & 100.00\% & 69.06 & 69.11 & 72.41\everaGain{3.34} \\
        ARC & 3,548 & 100.00\% & 96.98 & 97.01 & 97.24\everaGain{0.25} \\
        $\alpha$NLI & 1,532 & 100.00\% & 78.20 & 78.10 & 79.83\everaGain{1.63} \\
        Banking77 & 0 & 0.00\% & \everaMissing & \everaMissing & \everaMissing \\
        Belebele & 109,800 & 100.00\% & 73.76 & 73.75 & 75.14\everaGain{1.38} \\
        BIG-bench & 12,747 & 96.36\% & 71.03 & 71.01 & 72.88\everaGain{1.85} \\
        BoolQ & 3,270 & 100.00\% & 88.90 & 88.88 & 89.39\everaGain{0.49} \\
        C-Eval & 12,342 & 100.00\% & 75.89 & 75.85 & 76.74\everaGain{0.85} \\
        CLINC150 & 0 & 0.00\% & \everaMissing & \everaMissing & \everaMissing \\
        CommonsenseQA & 1,221 & 100.00\% & 81.41 & 81.41 & 82.80\everaGain{1.39} \\
        Emotion & 2,000 & 100.00\% & 57.20 & 56.97 & 59.05\everaGain{1.85} \\
        Financial PhraseBank & 970 & 100.00\% & 67.94 & 67.68 & 69.59\everaGain{1.65} \\
        GoEmotions (macro F1) & 5,427 & 100.00\% & 24.04 & 24.05 & 25.12\everaGain{1.08} \\
        HellaSwag & 10,042 & 100.00\% & 87.62 & 87.73 & 89.18\everaGain{1.56} \\
        HelpSteer2 (mean $\rho$) & 1,038 & 100.00\% & 37.97 & 37.93 & 39.84\everaGain{1.87} \\
        \bottomrule
    \end{tabularx}
    \caption{Paired Qwen3.5-9B JEV results on public-text benchmarks, part 1. Non-accuracy metrics are specified in the benchmark name. Multi-seed rows report equal-weighted seed averages.}
    \label{tab:qwen_jev_text_a}
\end{table}

\begin{table}[!htbp]
    \centering
    \small
    \setlength{\tabcolsep}{3pt}
    \renewcommand{\arraystretch}{1.30}
    \begin{tabularx}{\textwidth}{@{} L{1.45}R{0.83}R{0.85}R{0.77}R{1.00}R{1.10} @{}}
        \arrayrulecolor{everaRule}\toprule
        \textbf{\color{everaHeading}Benchmark} & $N$ & \textbf{\color{everaHeading}Coverage} & \textbf{\color{everaHeading}Base} & \textbf{\color{everaHeading}Frozen $P/G$} & \textbf{\color{everaHeading}EVERA} \\
        \midrule
        IMDb & 25,000 & 100.00\% & 95.66 & 95.65 & 95.54\everaLoss{0.12} \\
        Language ID & 0 & 0.00\% & \everaMissing & \everaMissing & \everaMissing \\
        MMLU & 14,042 & 100.00\% & 77.55 & 77.57 & 78.91\everaGain{1.36} \\
        OpenAI Moderation (AUPRC) & 1,680 & 100.00\% & 66.49 & 66.49 & 67.42\everaGain{0.93} \\
        PAWS & 8,000 & 100.00\% & 79.05 & 79.03 & 80.15\everaGain{1.10} \\
        Prompt Injections & 116 & 100.00\% & 74.14 & 74.14 & 75.86\everaGain{1.72} \\
        PubMedQA & 1,000 & 100.00\% & 73.90 & 73.75 & 73.70\everaLoss{0.20} \\
        Rotten Tomatoes & 1,066 & 100.00\% & 90.62 & 90.62 & 90.90\everaGain{0.28} \\
        SIB-200 & 41,820 & 100.00\% & 76.67 & 76.67 & 77.21\everaGain{0.54} \\
        SMS Spam (F1) & 5,574 & 100.00\% & 90.92 & 90.96 & 91.15\everaGain{0.23} \\
        SST-2 & 872 & 100.00\% & 95.18 & 95.18 & 95.18\everaTie \\
        SST-5 & 2,210 & 100.00\% & 50.50 & 50.48 & 52.31\everaGain{1.81} \\
        STS-B (Spearman $\rho$) & 1,379 & 100.00\% & 86.17 & 86.20 & 86.62\everaGain{0.45} \\
        SummEval (group $\rho$) & 1,600 & 100.00\% & 50.63 & 50.67 & 52.91\everaGain{2.28} \\
        ToxicChat (F1) & 5,083 & 100.00\% & 76.92 & 76.92 & 76.74\everaLoss{0.18} \\
        ToxiGen & 940 & 100.00\% & 81.81 & 81.81 & 82.34\everaGain{0.53} \\
        UNFAIR-ToS (micro F1) & 1,607 & 100.00\% & 30.42 & 30.41 & 32.56\everaGain{2.14} \\
        WinoGrande & 1,267 & 100.00\% & 74.98 & 75.02 & 76.64\everaGain{1.66} \\
        \bottomrule
    \end{tabularx}
    \caption{Paired Qwen3.5-9B JEV results on public-text benchmarks, part 2. Non-accuracy metrics are specified in the benchmark name. Multi-seed rows report equal-weighted seed averages.}
    \label{tab:qwen_jev_text_b}
\end{table}

\FloatBarrier
\clearpage
\subsection{Reference Agreement}

Table~\ref{tab:qwen_jev_dist} reports paired agreement with the reference-distribution argmax across all 18 evaluation sources.

\begin{table}[!htbp]
    \centering
    \small
    \setlength{\tabcolsep}{3pt}
    \renewcommand{\arraystretch}{1.185}
    \begin{tabularx}{\textwidth}{@{} L{1.45}R{0.83}R{0.85}R{0.77}R{1.00}R{1.10} @{}}
        \arrayrulecolor{everaRule}\toprule
        \textbf{\color{everaHeading}Benchmark} & $N$ & \textbf{\color{everaHeading}Coverage} & \textbf{\color{everaHeading}Base} & \textbf{\color{everaHeading}Frozen $P/G$} & \textbf{\color{everaHeading}EVERA} \\
        \midrule
        AutoTrust OOD & 13,058 & 100.00\% & 92.56 & 92.51 & 93.00\everaGain{0.44} \\
        AutoTrust extra test & 14,261 & 100.00\% & 77.84 & 77.68 & 79.52\everaGain{1.68} \\
        AutoTrust held-out & 29,955 & 100.00\% & 85.90 & 85.80 & 86.61\everaGain{0.71} \\
        JEV style panel & 3,276 & 99.97\% & 82.14 & 82.19 & 83.42\everaGain{1.28} \\
        JevBench-Open & 231 & 100.00\% & 79.65 & 79.65 & 82.68\everaGain{3.03} \\
        KEV DevTools v1 & 1,073 & 100.00\% & 67.38 & 67.29 & 69.99\everaGain{2.61} \\
        KEV Documents v1 & 936 & 100.00\% & 86.22 & 86.06 & 85.90\everaLoss{0.32} \\
        KEV Hard v1 & 1,088 & 100.00\% & 63.33 & 63.24 & 66.27\everaGain{2.94} \\
        KEV Transfer v4 & 764 & 100.00\% & 80.89 & 80.89 & 82.33\everaGain{1.44} \\
        MMLU-Pro-1K & 1,000 & 100.00\% & 53.30 & 53.20 & 56.00\everaGain{2.70} \\
        Nimble holdout & 324 & 100.00\% & 83.64 & 83.64 & 84.57\everaGain{0.93} \\
        Nimble public & 3,180 & 81.96\% & 73.93 & 73.85 & 75.28\everaGain{1.35} \\
        Open JEV OOD & 758 & 99.74\% & 81.93 & 81.86 & 82.85\everaGain{0.92} \\
        Procedural test & 1,229 & 91.92\% & 83.89 & 83.81 & 85.03\everaGain{1.14} \\
        Scienthoon OOD & 873 & 100.00\% & 78.24 & 78.24 & 79.04\everaGain{0.80} \\
        SEMIF external & 252 & 100.00\% & 96.03 & 96.03 & 96.03\everaTie \\
        Tasksource JEV test & 958 & 95.99\% & 68.68 & 68.95 & 70.04\everaGain{1.36} \\
        Typed Decisions test & 2,000 & 100.00\% & 67.90 & 67.90 & 69.05\everaGain{1.15} \\
        \bottomrule
    \end{tabularx}
    \caption{Paired Qwen3.5-9B JEV agreement with the reference-distribution argmax. All scores are percentages. Multi-seed rows report equal-weighted seed averages.}
    \label{tab:qwen_jev_dist}
\end{table}

\FloatBarrier
\subsection{LLaDA2.0-Uni JEV Breakdown}

Tables~\ref{tab:evera_jev_multimodal} and~\ref{tab:evera_jev_distribution} report DecisionBench, vision-language, and reference-agreement results for the evolved LLaDA2.0-Uni checkpoint.

\begin{table}[!htbp]
    \centering
    \small
    \renewcommand{\arraystretch}{1.16}
    \begin{tabular*}{\textwidth}{@{\extracolsep{\fill}}llrr@{}}
        \arrayrulecolor{everaRule}\toprule
        \textbf{\color{everaHeading}Benchmark} & \textbf{\color{everaHeading}Metric} & $N$ & \textbf{\color{everaHeading}EVERA} \\
        \midrule
        DecisionBench Hard, No-UL & Accuracy & 128 & 65.63 \\
        DecisionBench Hard, Choice & Accuracy & 73 & 54.79 \\
        DecisionBench Hard, Score & Spearman $\rho$ & 55 & 39.87 \\
        DecisionBench Medium, No-UL & Accuracy & 128 & 82.03 \\
        DecisionBench Medium, Choice & Accuracy & 73 & 80.82 \\
        DecisionBench Medium, Score & Spearman $\rho$ & 55 & 85.36 \\
        BLINK & Macro accuracy & 1,901 & 70.18 \\
        MMStar & Accuracy & 1,498 & 73.90 \\
        VisA & Macro AUROC & 4,324 & 90.38 \\
        Hallusion & Accuracy & 951 & 78.23 \\
        InfoVQA & Accuracy & 800 & 91.88 \\
        MMBench & Accuracy & 1,000 & 89.90 \\
        POPE & Accuracy & 900 & 91.67 \\
        RealWorldQA & Accuracy & 591 & 79.02 \\
        \bottomrule
    \end{tabular*}
    \caption{JEV results for the evolved LLaDA2.0-Uni checkpoint on DecisionBench and vision-language benchmarks on a 0 to 100 scale.}
    \label{tab:evera_jev_multimodal}
\end{table}

\begin{table}[!htbp]
    \centering
    \small
    \begin{tabular*}{\textwidth}{@{\extracolsep{\fill}}lrr@{}}
        \arrayrulecolor{everaRule}\toprule
        \textbf{\color{everaHeading}Benchmark} & $N$ & \textbf{\color{everaHeading}EVERA} \\
        \midrule
        JEV style panel & 3,276 & 84.40 \\
        JevBench-Open & 231 & 82.25 \\
        KEV DevTools v1 & 1,073 & 72.23 \\
        KEV Documents v1 & 936 & 87.93 \\
        KEV Hard v1 & 1,088 & 68.01 \\
        KEV Transfer v4 & 764 & 83.90 \\
        MMLU-Pro-1K & 1,000 & 59.80 \\
        Nimble holdout & 324 & 88.27 \\
        Nimble public & 3,180 & 77.30 \\
        Open JEV OOD & 758 & 84.96 \\
        Procedural test & 1,229 & 85.52 \\
        Scienthoon OOD & 873 & 79.90 \\
        SEMIF external & 252 & 96.43 \\
        Tasksource JEV test & 958 & 72.34 \\
        Typed Decisions test & 2,000 & 72.65 \\
        AutoTrust OOD & 13,058 & 92.88 \\
        AutoTrust extra test & 14,261 & 78.67 \\
        AutoTrust held-out & 29,955 & 86.42 \\
        \bottomrule
    \end{tabular*}
    \caption{JEV agreement with the reference-distribution argmax for the evolved LLaDA2.0-Uni checkpoint across 18 sources in percent. Multi-seed rows (including Scienthoon OOD) report equal-weighted seed averages.}
    \label{tab:evera_jev_distribution}
\end{table}

\FloatBarrier
\section{Evaluation Protocols and Data Reuse}
\label{app:all_comparison_tracks}

Each evaluation track fixes a prediction interface and evaluator, while published baselines retain their original settings.
\paragraph{Text reasoning and code.}
GSM8K~\citep{everaGSM} tests multi-step arithmetic on 1,319 grade-school word problems. MATH-500~\citep{everaMATH,everaMATHSubset} comprises 500 competition problems from the MATH test set. For MMLU~\citep{hendrycks2021mmlu}, we score generated answers to 14,042 multiple-choice questions across 57 subjects. We evaluate Python code generation on HumanEval~\citep{everaHumanEval} (164 tasks) and MBPP~\citep{everaMBPP} (500 tasks). HumanEval+~\citep{everaEvalPlus} and MBPP+~\citep{everaMBPPPlus} use expanded test suites for 164 and 378 tasks, respectively. Table~\ref{tab:evera_generation} compares Base and \textit{EVERA} under matched generation and scoring settings. Table~\ref{tab:evera_published_solver} presents the baseline comparisons.

\paragraph{Visual question answering.}
For free-answer evaluation, we use MMStar~\citep{chen2024mmstar} for questions that require visual evidence (1,500 questions) and MMMU-val~\citep{everaMMMU} for college-level reasoning across disciplines (900). MathVista-mini, the 1,000-question \texttt{testmini} split of MathVista~\citep{everaMathVista}, tests mathematical reasoning in visual contexts. RealWorldQA~\citep{everaRealWorldQA} tests spatial understanding in real scenes (765 questions). For JEV candidate ranking, we use filtered subsets of MMStar (1,498) and RealWorldQA (591) as shown in Table~\ref{tab:qwen_jev_visual_decision}. For LLaDA2.0-Uni Base, \textit{EVERA}, and matched baselines on MathVista-mini, we use the original image and query, greedy block decoding, direct answer extraction, and the benchmark normalization rules. Our compute budget for the full comparison limited us to $512^2$ pixels per image across these runs, below the $800^2$ default in the released LLaDA2.0-Uni preprocessor. We count answers that fail normalization as incorrect. In the Base evaluation, the image, query, and generated answer share an 8,192-token context window. Of 1,000 responses, 29 reached the length limit. Overall, Base achieved 35.60\% accuracy on MathVista-mini, compared with the published score of 68.1\%. Tables~\ref{tab:evera_generation} and~\ref{tab:published_native_vqa} give the paired and published results, respectively.

\paragraph{Decision prediction and robustness.}
The decision evaluations include DecisionBench, MMStar, and MMLU-Pro-1K, our seeded sample of 1,000 questions from MMLU-Pro~\citep{wang2024mmlupro}. We measure top-choice agreement on the 231 public JevBench items (JevBench-Open)~\citep{everaJevBench}. The open-readout comparison also reports accuracy on these items and the Capability score on 2,352 OpenDecisions questions~\citep{geuter2026jeff}. The comparisons include the three aligned UMM Base checkpoints, Jeff, AutoTrust, Jev-Omni, and RSI-Jev (Tables~\ref{tab:evera_published_jev_pressure_domains}, \ref{tab:evera_published_jev_pressure}--\ref{tab:evera_published_jev_open}). Tables~\ref{tab:evera_jev_main} and~\ref{tab:qwen_jev_visual_decision} report paired Qwen results. Appendix~\ref{app:evera_jev} also reports LLaDA2.0-Uni results for DecisionBench, vision-language tasks, and reference agreement. The distribution and pressure evaluations use 29,955 AutoTrust held-out, 13,058 out-of-distribution, and 14,261 extra test cases, with pressure tests spanning two to sixteen options. Table~\ref{tab:qwen_jev_dist} gives the 18 distribution results, and Appendix~\ref{app:evera_published_baselines} gives the AutoTrust comparisons.

\paragraph{GUI grounding.}
Given an instruction, the model locates the target element on a screenshot. ScreenSpot-v2~\citep{wu2025osatlas} covers mobile, desktop, and web interfaces. ScreenSpot-Pro~\citep{li2025screenspotpro} focuses on high-resolution screenshots of professional software. On both benchmarks, we compare native JEV coordinates, free-form LM coordinates, Grammar, and JSON (Appendix~\ref{app:evaluation_units}). Tables~\ref{tab:evera_generation} and~\ref{tab:evera_gui_full} report these scores across the three backbones. Table~\ref{tab:curriculum_controls} covers the matched self-evolution baselines, Table~\ref{tab:qwen_curriculum_schedules} covers the Qwen replay control, and Table~\ref{tab:published_gui_2026} gives the published references. For ScreenSpot in Table~\ref{tab:curriculum_controls}, each model scores digits 0--9 at six positions in one pass, first three for $x$ and then three for $y$. Each axis ranges from 0 to 999. We test whether $(xW/1000,yH/1000)$ lies inside the target box for an image of width $W$ and height $H$. In Table~\ref{tab:evera_gui_visual_evidence}, we fix the checkpoint and queries. For each query, the JEV head ranks the same ordered points across original, blank, and mismatched screenshots. A point falls inside the box for 713 of 1,581 queries (45.10\%).

\paragraph{Image synthesis.}
GenEval~\citep{ghosh2023geneval} tests object counts, colors, and spatial relations (553 prompts), while DPG-Bench~\citep{hu2024ella} tests adherence to detailed descriptions (1,065). We use the English prompts from OneIG-Bench~\citep{everaOneIG} (OneIG-EN, 1,120) to assess alignment, style, and text rendering, and from UniGenBench~\citep{everaUniGen} (UniGenBench-EN, 600) to assess fine-grained semantic consistency. CVTG-2K~\citep{everaCVTG} tests text rendering across multiple image regions (2,000), and WISE~\citep{everaWISE} tests whether generated images reflect world knowledge (1,000). The comparisons cover native UMM Base, the decoder-only control, standalone Z-Image, BAGEL/UniCorn, and SDXL/BIDPO. Table~\ref{tab:evera_generation} reports the paired Base and EVERA scores, Table~\ref{tab:supervised_image_evidence} reports the decoder control, and Appendix~\ref{app:evera_published_baselines} gives the published references. Frozen and evolved $G$ share prompts, draw counts, seeds, decoding steps, resolutions, and the pixel decoder.

\paragraph{Decision data reuse and verification accounting.}\label{app:compute}
Excluding the three AutoTrust splits leaves 15 subsets, 14,791 cases, and 18,793 decisions. These include JevBench-Open, the seeded MMLU-Pro-1K sample, Nimble, KEV transfer, hard, documents and devtools, procedural decisions, and Open JEV OOD. After benchmark exclusions, we score 17,942 decisions (95.47\%). MMStar and RealWorldQA evaluate candidate ranking and free answers separately. For typed decisions, we report top-choice accuracy and agreement with the reference-distribution argmax.

In Table~\ref{tab:curriculum_controls}, each method follows its own training procedure. \textit{EVERA} uses $m=64$ proposals per round and counts only updates accepted by the gate (Appendix~\ref{app:evera_reporting}).

\paragraph{Worst-case paired significance bounds.}
For two binary predictions per item with $x<y$ total hits on the same $N$ items, put $d=y-x$. If the lower-scoring model alone succeeds on $b$ items, the other alone succeeds on $b+d$. Under the exact McNemar null of independent, equally likely discordance directions, the largest possible two-sided $p$-value given the margins is
\[
 \max_{0\le b\le\min(x,N-y),\ b\in\mathbb Z}
 \min\!\left\{1,\;2\Pr\!\left[\operatorname{Binomial}(2b+d,1/2)\le b\right]\right\}.
\]
On MathVista-mini, the bounds for LLaDA2.0-Uni are $p\le0.0026$ against Base (356 to 442 hits out of 1,000) and $p\le0.0083$ against MM-Zero (366 to 442). Against Tool-R0 the bounds are $p\le3.82\times10^{-6}$ on ScreenSpot-v2 (493 to 650 of 1,272) and $p\le3.5\times10^{-8}$ on ScreenSpot-Pro (234 to 370 of 1,581). These per-comparison bounds treat each query as an independent binary pair and characterize item-level sampling uncertainty for the evaluated checkpoints.

\paragraph{Decision reliability controls.}
Guided Permutation Scoring~\citep{fatemi2026gps} provides an option-order control for frozen decision models (Table~\ref{tab:evera_jev_main}).
The trustworthy-verdict protocol of \citet{kumar2026verdicts} jointly tracks correctness, reproducibility, and order invariance, and MM-JudgeBias~\citep{lee2026mmjudgebias} motivates visual-evidence controls comparing the original image, a blank image, and a mismatched image under identical query and option order (Table~\ref{tab:evera_gui_visual_evidence}).

\section{External Baselines}
\label{app:evera_published_baselines}
\label{app:recent_comparisons}
\label{app:typed_decision_comparisons}

\subsection{Text, Code, and VQA Baselines}

Tables~\ref{tab:evera_published_solver} and~\ref{tab:published_native_vqa} report text and code generation scores and native visual QA accuracy, respectively.

\begin{table}[!htbp]
    \centering
    \small
    \setlength{\tabcolsep}{5pt}
    \begin{tabular*}{\textwidth}{@{\extracolsep{\fill}}l*{6}{r}@{}}
        \arrayrulecolor{everaRule}\toprule
        \textbf{\color{everaHeading}Model} & \shortstack{GSM8K\\1,319} & \shortstack{MATH-500\\500} & \shortstack{HumanEval\\164} & \shortstack{HumanEval+\\164} & \shortstack{MBPP\\500} & \shortstack{MBPP+\\378} \\
        \midrule
        LLaDA-8B    & 70.96 & 28.60 & 34.15 & 29.27 & 40.40 & 46.03 \\
        Dream-7B    & 75.13 & 35.20 & 43.90 & 37.80 & 55.60 & 57.94 \\
        \midrule
        \rowcolor{everaBand}[0pt][0pt]\multicolumn{7}{@{}l@{}}{\textbf{\color{everaHeading}Reasoning-tuned references}} \\
        R1-Distill-Qwen-7B & 91.74 & 92.8 & 87.20 & 84.15 & 59.20 & 62.43 \\
        Qwen3-8B thinking & 95.53 & 95.1$^{*}$ & 90.85 & 85.37 & 80.80 & 78.31 \\
        Qwen3-8B-DMS-8x thinking & 95.45 & 95.5$^{*}$ & 93.29 & 89.02 & 81.20 & 78.04 \\
        R-Zero-8B~\citep{huang2026rzero} & 94.09 & 82.00 & 38.41 & 34.15 & 59.00 & 55.29 \\
        Agent0-8B~\citep{xia2026agentzero} & 94.5 & 71.60 & 37.80 & 34.15 & 57.20 & 53.70 \\
                ReflexiCoder-8B~\citep{jiang2026reflexicoder} & 95.91 & 90.40 & 94.51 & 87.20 & 81.80 & 78.57 \\
        TRAE (Qwen3-8B)~\citep{du2026echotrap} & 93.0 & 82.4 & 40.85 & 35.98 & 57.00 & 54.23 \\
        \bottomrule
    \end{tabular*}
    \caption{Text and code generation baseline comparisons in percent. For Qwen3-8B thinking, HumanEval and HumanEval+ use the same solutions generated with a 32,768-token budget. $^{*}$The \href{https://huggingface.co/nvidia/Qwen3-8B-DMS-8x}{NVIDIA model card} reports MATH-500 means over three runs.}
    \label{tab:evera_published_solver}
\end{table}

\begin{table}[!htbp]
    \centering
    \small
    \begin{tabular*}{\textwidth}{@{\extracolsep{\fill}}lrrrr@{}}
        \arrayrulecolor{everaRule}\toprule
        \textbf{\color{everaHeading}Model} & \textbf{\color{everaHeading}MMStar} & \textbf{\color{everaHeading}MMMU-val} & \textbf{\color{everaHeading}MathVista-mini} & \textbf{\color{everaHeading}RealWorldQA} \\
        \midrule
        Qwen2.5-VL-7B & 63.9 & 51.3 & 68.2 & 68.5 \\
        BAGEL & 67.0 & 55.3 & 73.1 & 73.9 \\
        LLaDA2.0-Uni & 64.1 & 50.1 & 68.1 & 66.7 \\
        \bottomrule
    \end{tabular*}
    \caption{Published native vision-language answer accuracy in percent from Table 2 of the LLaDA2.0-Uni report~\citep{inclusionai2026lladauni}. Our MathVista-mini evaluation uses a different protocol (Appendix~\ref{app:all_comparison_tracks}). With greedy block decoding through the language model head and direct answer extraction, LLaDA2.0-Uni scores 35.60 for Base and 44.20 for \textit{EVERA} (Table~\ref{tab:evera_generation}).}
    \label{tab:published_native_vqa}
\end{table}

\FloatBarrier
\subsection{Image-Generation Baselines}

Table~\ref{tab:evera_published_image} summarizes published image generation baselines from LLaDA2.0-Uni~\citep{inclusionai2026lladauni}, and Table~\ref{tab:accepted_image_2026} compiles 2026 image synthesis methods including UniCorn~\citep{fang2026unicorn}, UniGen-1.5~\citep{tian2026unigen}, CGPO~\citep{li2026cgpo}, PixelDiT~\citep{yu2026pixeldit}, ThinkGen~\citep{jiao2026thinkgen}, and BIDPO~\citep{liu2026bidpo} under each method's training and sampling setup.
ThinkGen with chain-of-thought additionally reports 0.84 word accuracy and 0.94 normalized edit distance on CVTG-2K.

\begin{table}[!htbp]
    \centering
    \small
    \setlength{\tabcolsep}{5pt}
    \begin{tabular*}{\textwidth}{@{\extracolsep{\fill}}l*{6}{r}@{}}
        \arrayrulecolor{everaRule}\toprule
        \textbf{\color{everaHeading}Model} & \shortstack{GenEval\\553} & \shortstack{DPG-Bench\\1,065} & \shortstack{OneIG-EN\\1,120} & \shortstack{UniGenBench-EN\\600} & \shortstack{CVTG-2K\\2,000} & \shortstack{WISE\\1,000} \\
        \midrule
        LLaDA2.0-Uni 50 steps & 0.89 & 87.76 & 0.505 & 79.63 & 0.765 & 0.68 \\
        LLaDA2.0-Uni 8 steps & 0.87 & 87.24 & 0.500 & 79.76 & \everaMissing & 0.68 \\
        BAGEL & 0.82 & 85.07 & 0.361 & 61.53 & 0.356 & 0.52 \\
        Qwen-Image & 0.87 & 88.32 & 0.539 & 78.36 & 0.829 & 0.62 \\
        FLUX.1 Dev & 0.66 & 83.84 & 0.434 & 61.30 & 0.496 & 0.50 \\
        Seedream 3.0 & 0.84 & 88.27 & 0.530 & 78.41 & 0.592 & \everaMissing \\
        Z-Image-Turbo & 0.82 & 84.86 & 0.528 & \everaMissing & 0.858 & \everaMissing \\
        Janus-Pro & 0.80 & 84.19 & 0.267 & 61.61 & \everaMissing & 0.35 \\
        OmniGen2 & 0.80 & 83.57 & 0.475 & 63.09 & \everaMissing & \everaMissing \\
        Lumina-DiMOO & 0.88 & 86.04 & 0.460 & 71.12 & 0.590 & 0.40 \\
        InternVL-U & 0.85 & 85.18 & 0.500 & \everaMissing & 0.623 & 0.46 \\
        \bottomrule
    \end{tabular*}
    \caption{Published image generation reference scores from LLaDA2.0-Uni~\citep{inclusionai2026lladauni}, Tables 3 to 8 and 14. Step counts refer to the pixel decoder. DPG-Bench and UniGenBench-EN use a 0 to 100 scale, while the remaining columns use a 0 to 1 scale.}
    \label{tab:evera_published_image}
\end{table}

\begin{table}[!htbp]
    \centering
    \small
    \begin{tabular*}{\textwidth}{@{\extracolsep{\fill}}llrrrr@{}}
        \arrayrulecolor{everaRule}\toprule
        \textbf{\color{everaHeading}Method} & \textbf{\color{everaHeading}Source} & \textbf{\color{everaHeading}GenEval} & \textbf{\color{everaHeading}DPG-Bench} & \textbf{\color{everaHeading}OneIG-EN} & \textbf{\color{everaHeading}WISE} \\
        \midrule
        BAGEL, UniCorn parent & UniCorn, Table 1 & 0.78 & 84.0 & 0.361 & 0.50 \\
        UniCorn~\citep{fang2026unicorn} & ACL, Table 1 & 0.82 & 86.8 & 0.426 & 0.55 \\
        UniGen-1.5~\citep{tian2026unigen} & CVPR, Supplement Table E & 0.89 & 86.83 & \everaMissing & \everaMissing \\
        CGPO~\citep{li2026cgpo} & CVPR, Tables 1 and 3 & 0.96 & 85.5 & \everaMissing & \everaMissing \\
        PixelDiT~\citep{yu2026pixeldit} & CVPR & 0.74 & 83.5 & \everaMissing & \everaMissing \\
        ThinkGen CoT~\citep{jiao2026thinkgen} & CVPR, Tables 2 and 4 & 0.89 & 85.87 & \everaMissing & 0.76 \\
        SDXL, BIDPO parent & BIDPO, Tables 3 and 4 & 0.53 & 73.38 & \everaMissing & \everaMissing \\
        SDXL-BIDPO~\citep{liu2026bidpo} & CVPR, Tables 3 and 4 & 0.62 & 78.84 & \everaMissing & \everaMissing \\
        \bottomrule
    \end{tabular*}
    \caption{Published image generation comparisons from 2026 proceedings. GenEval, OneIG-EN, and WISE are on a 0 to 1 scale; DPG-Bench is on a 0 to 100 scale. Each row retains its source evaluation setup.}
    \label{tab:accepted_image_2026}
\end{table}

\subsection{GUI Baselines}

Table~\ref{tab:published_gui_2026} compiles recent GUI grounding baselines under their published coordinate protocols, including GUI0~\citep{wang2026gui0}, GUI-G2-7B~\citep{tang2026guig2}, DRS-GUI~\citep{liu2026drsgui}, UI-AGILE-7B~\citep{lian2026uiagile}, GUI-Spotlight~\citep{lei2026guispotlight}, and ZonUI-3B~\citep{hsieh2026zonui}.

\begin{table}[!htbp]
    \centering
    \small
    \setlength{\tabcolsep}{3pt}
    \begin{tabular*}{\textwidth}{@{\extracolsep{\fill}}p{0.31\textwidth}p{0.34\textwidth}rr@{}}
        \arrayrulecolor{everaRule}\toprule
        \textbf{\color{everaHeading}Method} & \textbf{\color{everaHeading}Evaluation} & \textbf{\color{everaHeading}SS-v2 (\%)} & \textbf{\color{everaHeading}SS-Pro (\%)} \\
        \midrule
        GUI0 (Qwen2.5-VL-32B)~\citep{wang2026gui0} & ACL, zero-shot transfer & \everaMissing & 64.1 \\
        GUI-G2-7B~\citep{tang2026guig2} & AAAI, direct grounding & 93.3 & 47.5 \\
        Qwen2.5-VL-7B + DRS-GUI~\citep{liu2026drsgui} & CVPR, region search & 90.5 & 40.9 \\
        UI-AGILE-7B~\citep{lian2026uiagile} & Official Pro leaderboard & 91.75 & 47.9 \\
        GUI-Spotlight~\citep{lei2026guispotlight} & ICML, iterative cropping & 85.53 & 52.8 \\
        ZonUI-3B~\citep{hsieh2026zonui} & WACV, direct grounding & 86.4 & 28.7 \\
        \bottomrule
    \end{tabular*}
    \caption{\textbf{GUI grounding.} We evaluated UI-AGILE-7B and GUI-Spotlight locally on the 1,272 ScreenSpot-v2 items. On ScreenSpot-Pro, the GUI0 study reports 39.4 for Qwen2.5-VL-32B and 64.1 with GUI0. Other scores follow the published protocols.}
    \label{tab:published_gui_2026}
\end{table}

\FloatBarrier
\clearpage
\subsection{Pre-Evolution Initialization and External Decision Baselines}

Tables~\ref{tab:evera_published_jev_pressure_domains}--\ref{tab:evera_published_jev_open} compile source-native typed-decision, candidate-count pressure, distribution robustness, and open decision-model protocols from AutoTrust~\citep{autotrust_jev27b_2026,autotrust_jev9b_2026}, TypeSafe Jev~\citep{deußer2026evaluatingbenchmarkingmodeljev}, Jeff~\citep{geuter2026jeff}, Jev-Omni~\citep{akhilaaa32026jevomni}, and RSI-Jev~\citep{gao2026rsijev} alongside our AutoTrust-aligned Base checkpoints (denoted AR, DLM, and Uni for Qwen3.5-9B, dQwen3.5-9B, and LLaDA2.0-Uni, respectively).

\begin{table}[!htbp]
    \centering
    \footnotesize
    \begin{tabular*}{\textwidth}{@{\extracolsep{\fill}}lrrrr@{}}
        \arrayrulecolor{everaRule}\toprule
        \textbf{\color{everaHeading}Model} & \textbf{\color{everaHeading}CLINC-150} & \textbf{\color{everaHeading}DBpedia} & \textbf{\color{everaHeading}GoEmotions} & \textbf{\color{everaHeading}MTOP} \\
        \midrule
        TypeSafe Jev & 94.5 & 90.0 & 47.0 & 76.0 \\
        \href{https://huggingface.co/autotrust/AutoTrust-Decider-Mini-9B}{AutoTrust-9B} & 87.5 & 85.5 & 32.5 & 72.0 \\
        \href{https://huggingface.co/autotrust/AutoTrust-Decider-Pro-27B}{AutoTrust-27B} & 93.0 & 88.5 & 41.5 & 73.0 \\
        AR Base & 89.00 & 84.50 & 32.50 & 74.00 \\
        DLM Base & 90.50 & 88.50 & 32.00 & 74.00 \\
        Uni Base & 79.50 & 79.00 & 31.00 & 60.50 \\
        \bottomrule
    \end{tabular*}
    \caption{Sixteen-option pressure test by domain, with 200 decisions per domain. External scores follow the AutoTrust model cards.}
    \label{tab:evera_published_jev_pressure_domains}
\end{table}

\FloatBarrier
\begingroup\footnotesize
\renewcommand{\arraystretch}{1.005}
\setlength{\LTpost}{0pt}
\setlength{\LTpre}{4pt}
\setlength{\LTcapwidth}{\linewidth}
\setlength{\tabcolsep}{4pt}
\begin{xltabular}{\linewidth}{@{} rL{1.08}L{0.92}rrr @{}}
\arrayrulecolor{everaRule}\toprule
        $N$ & \textbf{\color{everaHeading}Benchmark} & \textbf{\color{everaHeading}Metric} & \textbf{\color{everaHeading}TypeSafe Jev} & \textbf{\color{everaHeading}Qwen3.8-27B} & \textbf{\color{everaHeading}Gemma-4-E4B} \\
        \midrule
\endfirsthead
\arrayrulecolor{everaRule}\toprule
        $N$ & \textbf{\color{everaHeading}Benchmark} & \textbf{\color{everaHeading}Metric} & \textbf{\color{everaHeading}TypeSafe Jev} & \textbf{\color{everaHeading}Qwen3.8-27B} & \textbf{\color{everaHeading}Gemma-4-E4B} \\
        \midrule
\endhead
\bottomrule
\endfoot
\bottomrule
\addlinespace[7pt]
\caption{Published decision-model references from the Jev report and its accompanying evaluations~\citep{deußer2026evaluatingbenchmarkingmodeljev} on a 0 to 100 scale, where $N$ counts original evaluation instances. The 24-source macro-average excludes Language ID, Banking77, and CLINC150.}
    \label{tab:evera_published_jev_text} \\
\endlastfoot
7,600 & AG News & Accuracy & 88.5 & 86.7 & 86.2 \\
        25,000 & IMDB & Accuracy & 96.5 & 96.5 & 95.6 \\
        1,066 & Rotten Tomatoes & Accuracy & 93.3 & 93.2 & 90.1 \\
        872 & SST-2 & Accuracy & 96.4 & 95.4 & 95.2 \\
        2,000 & Emotion & Accuracy & 58.5 & 57.1 & 56.9 \\
        970 & Financial PhraseBank & Accuracy & 73.0 & 67.7 & 65.2 \\
        5,574 & SMS Spam & F1 & 93.8 & 94.0 & 90.2 \\
        10,000 & Language ID & Accuracy & 99.6 & 99.8 & 98.7 \\
        5,427 & GoEmotions & Macro F1 & 24.3 & 25.5 & 21.1 \\
        3,076 & Banking77 & Accuracy & 79.7 & 77.4 & 67.0 \\
        5,500 & CLINC150 & Accuracy & 89.5 & 88.8 & 68.3 \\
        41,820 & SIB-200 & Accuracy & 81.5 & 80.0 & 76.1 \\
        3,200 & ANLI & Accuracy & 73.9 & 74.0 & 53.9 \\
        10,800 & AfriXNLI & Accuracy & 64.0 & 63.6 & 51.5 \\
        8,000 & PAWS & Accuracy & 85.0 & 83.6 & 74.1 \\
        3,270 & BoolQ & Accuracy & 91.3 & 87.6 & 82.2 \\
        109,800 & Belebele & Accuracy & 86.7 & 77.8 & 68.4 \\
        1,000 & PubMedQA & Accuracy & 78.7 & 73.2 & 67.2 \\
        14,042 & MMLU & Accuracy & 91.8 & 81.7 & 67.4 \\
        12,342 & C-Eval & Accuracy & 83.9 & 79.4 & 53.7 \\
        13,228 & BIG-bench & Accuracy & 81.4 & 75.0 & 64.8 \\
        10,042 & HellaSwag & Accuracy & 95.5 & 94.9 & 82.9 \\
        1,267 & WinoGrande & Accuracy & 91.4 & 76.3 & 61.6 \\
        3,548 & ARC & Accuracy & 98.8 & 98.0 & 93.2 \\
        1,221 & CommonsenseQA & Accuracy & 88.2 & 85.6 & 74.9 \\
        1,532 & $\alpha$NLI & Accuracy & 83.9 & 84.9 & 77.8 \\
        940 & ToxiGen & Accuracy & 87.8 & 83.2 & 80.6 \\
        1,680 & OpenAI Moderation & Mean AUPRC & 71.7 & 70.8 & 57.6 \\
        5,083 & ToxicChat & F1 & 78.6 & 77.9 & 70.3 \\
        116 & Prompt Injections & Accuracy & 74.1 & 76.7 & 66.4 \\
        755 & AGB-DE & F1 & 20.4 & 0.0 & 6.6 \\
        1,607 & UNFAIR-ToS & Micro F1 & 49.9 & 58.2 & 30.2 \\
        1,379 & STS-B & Spearman $\rho$ & 89.0 & 89.6 & 81.4 \\
        2,210 & SST-5 & Accuracy & 57.9 & 57.5 & 52.8 \\
        1,600 & SummEval & Mean $\rho$ & 55.4 & 54.0 & 46.1 \\
        1,038 & HelpSteer2 & Mean $\rho$ & 41.2 & 44.3 & 38.5 \\
        29,320 & LLM-AggreFact & Mean balanced accuracy & 78.6 & 76.90 & 75.60 \\
        \midrule
        \everaMissing & Published Text acc. (24 sources) & Macro accuracy & 83.42 & 80.40 & 72.45 \\
\end{xltabular}
\endgroup
\clearpage
\paragraph{Candidate count and robustness.} Table~\ref{tab:evera_published_jev_pressure} varies the number of candidates for the same decision protocol. Accuracy declines for every model as the candidate set grows from 2 to 16. Table~\ref{tab:evera_published_jev_robustness} separates distribution fit, sensitivity to distractors, and sensitivity to option order.

\par\bigskip\noindent\begin{minipage}{\linewidth}
    \centering
    \small
    \renewcommand{\arraystretch}{1.26}
    \setlength{\tabcolsep}{4pt}
    \begin{tabular*}{\textwidth}{@{\extracolsep{\fill}}l*{4}{r}@{}}
        \arrayrulecolor{everaRule}\toprule
        \textbf{\color{everaHeading}Model} & $K=2$ & $K=4$ & $K=8$ & $K=16$ \\
        \midrule
        TypeSafe & 89.0 & 80.1 & 78.2 & 76.9 \\
        \href{https://huggingface.co/autotrust/AutoTrust-Decider-Mini-9B}{AutoTrust-9B} & 86.8 & 77.4 & 73.5 & 69.4 \\
        \href{https://huggingface.co/autotrust/AutoTrust-Decider-Pro-27B}{AutoTrust-27B} & 87.6 & 78.4 & 76.7 & 74.0 \\
        AR Base & 86.88 & 77.75 & 73.12 & 70.00 \\
        DLM Base & 86.75 & 78.38 & 74.00 & 71.25 \\
        Uni Base & 81.75 & 74.25 & 69.88 & 62.50 \\
        \bottomrule
    \end{tabular*}
    \captionsetup{hypcap=false,skip=9pt}\captionof{table}{\textbf{Accuracy by candidate count.} Each AutoTrust pressure test uses 800 instances with $K$ candidates per instance. Scores are percentages.}
    \label{tab:evera_published_jev_pressure}
\end{minipage}\par

\par\bigskip\noindent\begin{minipage}{\linewidth}
    \centering
    \small
    \renewcommand{\arraystretch}{1.26}
    \setlength{\tabcolsep}{4pt}
    \begin{tabular*}{\textwidth}{@{\extracolsep{\fill}}l*{5}{r}@{}}
        \arrayrulecolor{everaRule}\toprule
        \textbf{\color{everaHeading}Model} & \shortstack{Held-out KL$\downarrow$\\29,955} & \shortstack{OOD KL$\downarrow$\\13,058} & Near-miss$\uparrow$ & Unrelated$\uparrow$ & Flip rate$\downarrow$ \\
        \midrule
        \href{https://huggingface.co/autotrust/AutoTrust-Decider-Mini-9B}{AutoTrust-9B} & 0.021 & 0.234 & 87.5 & 97.5 & 11.5 \\
        \href{https://huggingface.co/autotrust/AutoTrust-Decider-Pro-27B}{AutoTrust-27B} & 0.019 & 0.104 & 90.7 & 98.3 & 7.4 \\
        AR Base & 0.01980 & 0.26292 & 85.00 & 96.50 & 29.88 \\
        DLM Base & 0.02059 & 0.35146 & 90.00 & 98.50 & 14.88 \\
        Uni Base & 0.04790 & 1.10072 & 78.25 & 90.75 & 42.69 \\
        \bottomrule
    \end{tabular*}
    \captionsetup{hypcap=false,skip=9pt}\captionof{table}{\textbf{Distribution fitting and decision robustness.} Each AutoTrust distractor suite contains 400 instances. The order-sensitivity test uses 800 instances, two seeds, and five permutations.}
    \label{tab:evera_published_jev_robustness}
\end{minipage}\par

\paragraph{Reported and open-readout scores.} Table~\ref{tab:evera_published_jev_native} retains each benchmark's original metric. Table~\ref{tab:evera_published_jev_open} compares models with an open readout. For JevBench-Open, these scores and the candidate-head results in Table~\ref{tab:evera_jev_main} use different answer interfaces.

\par\bigskip\noindent\begin{minipage}{\linewidth}
    \centering
    \small
    \renewcommand{\arraystretch}{1.26}
    \setlength{\tabcolsep}{2pt}
    \begin{tabularx}{\columnwidth}{@{} L{0.96}L{1.10}L{0.94}r @{}}
        \arrayrulecolor{everaRule}\toprule
        \textbf{\color{everaHeading}Model} & \textbf{\color{everaHeading}Benchmark} & \textbf{\color{everaHeading}Metric} & \textbf{\color{everaHeading}Score} \\
        \midrule
        Jev-Omni 12B & DecisionBench-medium & Scenario macro accuracy & 87.34 \\
        Jev-Omni 12B & JevBench & Group macro accuracy & 86.39 \\
        RSI-Jev v7.0-VL-4B & DecisionIndex-0.3 public & Index & 61.08 \\
        RSI-Jev v6.1-VL-27B & DecisionIndex-0.3 public & Index & 65.31 \\
        \bottomrule
    \end{tabularx}
    \captionsetup{hypcap=false,skip=9pt}\captionof{table}{\textbf{Jev-Omni and RSI-Jev.} Each score uses the metric reported for its benchmark.}
    \label{tab:evera_published_jev_native}
\end{minipage}\par

\par\bigskip\noindent\begin{minipage}{\linewidth}
    \centering
    \small
    \renewcommand{\arraystretch}{1.26}
    \setlength{\tabcolsep}{4pt}
    \begin{tabularx}{\columnwidth}{@{} L{1.59}R{0.72}R{0.69} @{}}
        \arrayrulecolor{everaRule}\toprule
        \textbf{\color{everaHeading}Model} & \textbf{\color{everaHeading}JevBench-Open} & \textbf{\color{everaHeading}OpenDecisions} \\
        \midrule
        TypeSafe & 86.6 & 80.1 \\
        Jeff-1.0-Large (three-seed mean as reported) & 92.1 & 84.4 \\
        Gemma 4 31B letter readout & 91.8 & 79.6 \\
        AR Base & 76.62 & 59.54 \\
        DLM Base & 75.32 & 56.57 \\
        Uni Base & 64.94 & 47.37 \\
        \bottomrule
    \end{tabularx}
    \captionsetup{hypcap=false,skip=9pt}\captionof{table}{\textbf{Open decision models.} Following Table 3 of \emph{Releasing the Inner Jev}, JevBench-Open reports accuracy on 231 public items with the original open readout. Table~\ref{tab:evera_jev_main} uses the JEV candidate head. OpenDecisions reports Capability on 2,352 items.}
    \label{tab:evera_published_jev_open}
\end{minipage}\par

\clearpage
\section{Qualitative Cases}
\label{app:qualitative}

\paragraph{GUI verification.} On three held-out Qwen3.5-9B queries, Hard64 hits each target and the GUI-warmstarted Base misses all three (Figure~\ref{fig:evera_gui_grounding}(a)). A separate 12-step JEV trace checks the browser profile after reopening it (Figure~\ref{fig:evera_gui_grounding}(b)).

\smallskip\noindent\begin{minipage}{\linewidth}
    \centering
    \includegraphics[width=\linewidth]{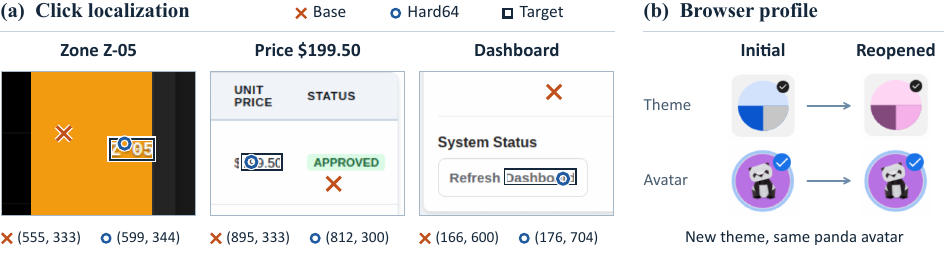}
    \captionsetup{hypcap=false}
    \captionof{figure}{\textbf{GUI verification.} (a) Boxes mark replayed targets. Click coordinates are normalized by viewport size and scaled by 1,000. (b) Reopening the profile confirms the change from blue to magenta. The panda avatar remains selected.}
    \label{fig:evera_gui_grounding}
    \label{fig:evera_qualitative}
\end{minipage}\par
\paragraph{Native synthesis.} Figure~\ref{fig:evera_native_generation} extends the two comparisons in Figure~\ref{fig:evera_intro}(b) to all four cases and three evolved backbones. We match images by case identifier. Table~\ref{tab:evera_generation} reports the generation scores discussed in Section~\ref{sec:main_results}.

\smallskip\noindent\begin{minipage}{\linewidth}
    \centering
    \includegraphics[width=0.985\linewidth]{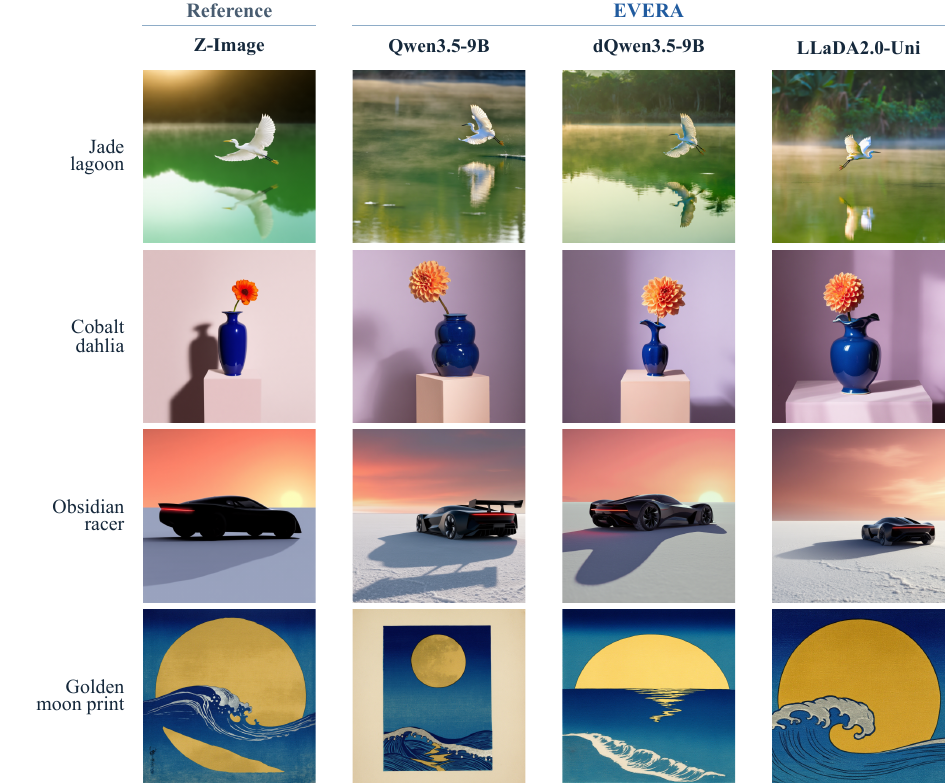}
    \captionsetup{hypcap=false}
    \captionof{figure}{\textbf{Image generation by case.} Z-Image appears alongside the three evolved backbones. The LLaDA2.0-Uni moon print is cropped for display.}
    \label{fig:evera_native_generation}
\end{minipage}

\clearpage
\paragraph{Task trajectories.} Figures~\ref{fig:evera_task_examples} and~\ref{fig:evera_sql_revision} use examples from a topic-guided LLaDA2.0-Uni run to illustrate how $P$ constructs tasks in specific domains. In Figure~\ref{fig:evera_sql_revision}, $P$ turns a question about a dancer's first employer into a check for employment in a particular year.

\medskip\noindent\begin{minipage}{\linewidth}
    \centering
    \includegraphics[width=\linewidth]{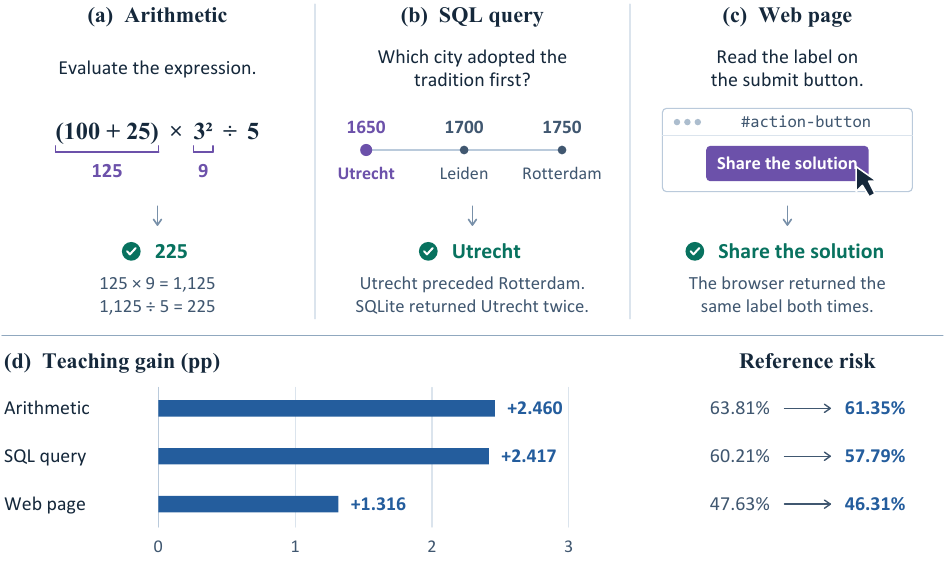}
    \captionsetup{hypcap=false}
    \captionof{figure}{\textbf{From proposal to verified answer.} (a--c) We average the rewards of two $S$ solutions per task. All six earn full reward. (d) Teaching gain is the drop in $J$'s reference risk after a trial update using only that task's gradient. Risk values are rounded for display.}
    \label{fig:evera_task_examples}
\end{minipage}\par\bigskip

\noindent\begin{minipage}{\linewidth}
    \centering
    \includegraphics[width=\linewidth]{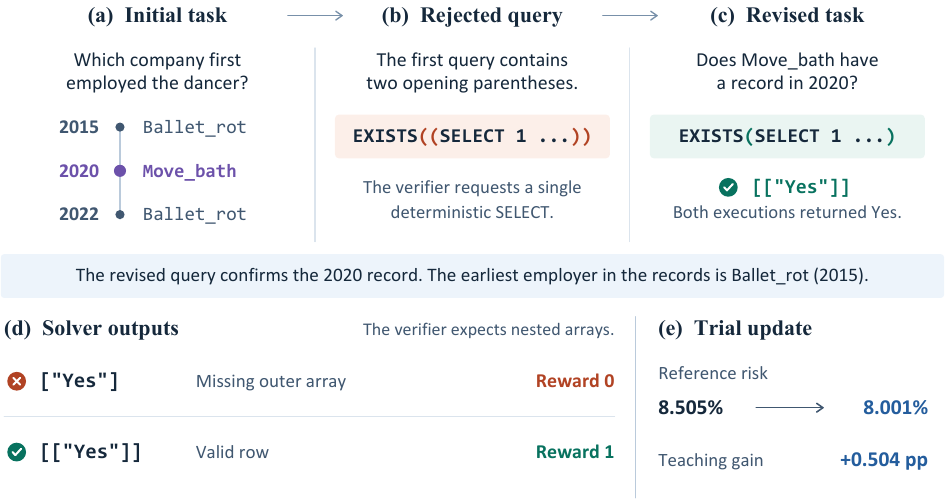}
    \captionsetup{hypcap=false}
    \captionof{figure}{\textbf{SQL revision and answer verification.} (a--c) SQLite returns one row containing \texttt{Yes} for the revised query. (d) Both solutions give the correct value, but only the second preserves the row structure. The mean reward is 0.5. (e) Both proposals count in Eq.~\eqref{eq:inner_loss}, although only the revised query contributes a gradient to $J$'s trial update.}
    \label{fig:evera_sql_revision}
\end{minipage}

\end{document}